\documentclass[10pt,twocolumn,letterpaper]{article}
\usepackage{paperstyle}

\makeatletter
\renewcommand\paragraph{\@startsection{paragraph}{4}{\z@}{0pt}{-0.5em}{\normalfont\normalsize\bfseries}}
\makeatother

\definecolor{linkblue}{rgb}{0.21,0.49,0.74}
\usepackage[pagebackref,breaklinks,colorlinks,allcolors=linkblue]{hyperref}

\title{LACo: A Lightweight Adapter for Data-Efficient Line Art Colorization with Foundation Models}

\usepackage{latexml}
\iflatexml
\author{Yuxin Zhao\\ The University of Tokyo\\ yuxinzhao@g.ecc.u-tokyo.ac.jp
\and Zihao Zhu\\ The University of Tokyo\\ zihao-zhu@g.ecc.u-tokyo.ac.jp
\and Zhiheng Zhang\\ The University of Tokyo\\ itsuki-nakano@g.ecc.u-tokyo.ac.jp
\and Akinobu Maejima\\ OLM Digital, Inc.\\ akinobu.maejima@olm.co.jp
\and Yuki Koyama\\ The University of Tokyo\\ koyama@pe.t.u-tokyo.ac.jp\\ Corresponding author}
\else
\author{
Yuxin Zhao$^{1}$, Zihao Zhu$^{1}$, Zhiheng Zhang$^{1}$, Akinobu Maejima$^{2}$, Yuki Koyama$^{1,*}$\\[0.4em]
{\normalsize $^{1}$The University of Tokyo\qquad $^{2}$OLM Digital, Inc.}\\[0.3em]
{\small\tt \{yuxinzhao, zihao-zhu, itsuki-nakano\}@g.ecc.u-tokyo.ac.jp,}\\
{\small\tt akinobu.maejima@olm.co.jp, koyama@pe.t.u-tokyo.ac.jp}
}
\fi
\graphicspath{{./pictures/}}

\usepackage{multirow}
\usepackage{booktabs}

\begin{document}
\twocolumn[{%
\renewcommand\twocolumn[1][]{#1}%
\maketitle
\begin{center}
    \centering
    \captionsetup{type=figure}
    \includegraphics[width=\textwidth]{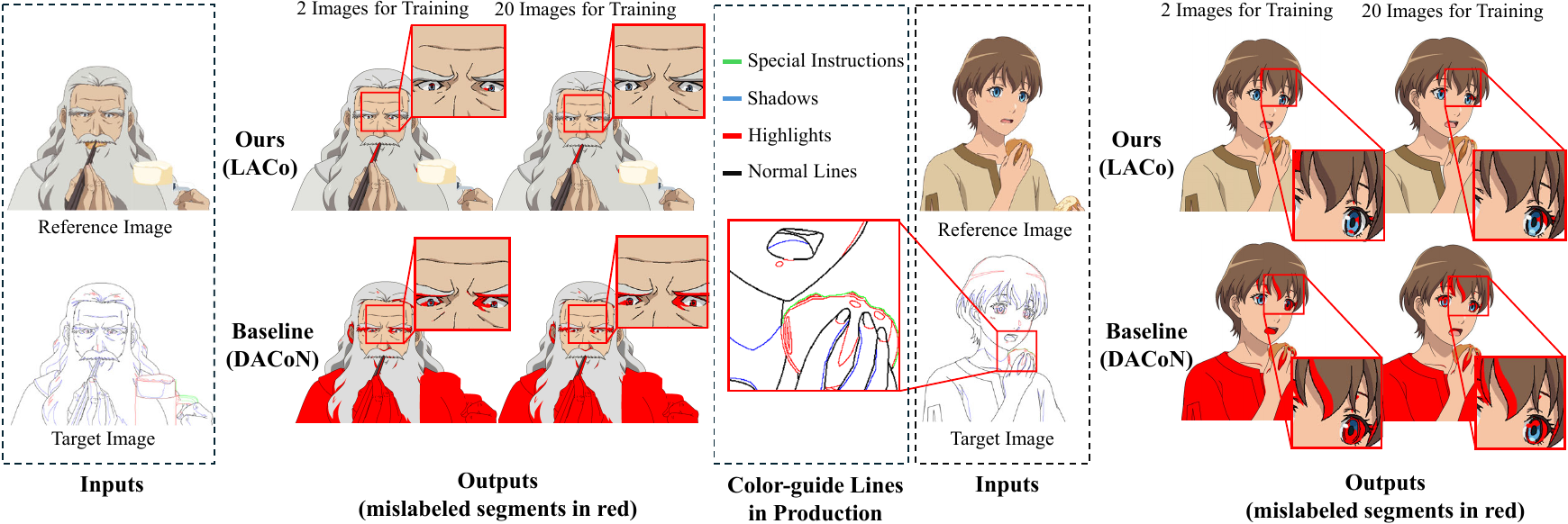}
    \captionof{figure}{LACo is a data-efficient framework that accurately colorizes line art with only a few colorized frames for training.
    Unlike DACoN~\cite{2}, which pairs DINOv2 with a heavy U-Net, LACo combines complementary Stable Diffusion and DINOv2 features with a lightweight, pluggable adapter that supplies two line art priors they lack: segment types indicated by color-guide lines from production and fine spatial details.
    LACo remains accurate even when trained on just 2 or 20 frames of real industrial animation data.
    \copyright Junpei Inuzuka, IMAGICA INFOS/Restaurant to Another World 2 Project.}
    \label{fig:teaser}
\end{center}%
}]
\iflatexml\else{\renewcommand\thefootnote{*}\footnotetext{Corresponding author.}}\fi
\begin{abstract}
In cel animation, line art colorization fills each line-enclosed segment with a single palette color, still largely by hand with paint bucket tools.
Recent methods automate this process by matching segments between colorized reference and target frames with frozen foundation models, but we identify two opportunities for more efficient adaptation.
First, color-guide lines, a production convention absent from natural images, are learned implicitly from raw line art, often requiring more data than early-stage production can provide.
Second, although frozen features already provide general correspondence, existing methods train a heavy U-Net from scratch to learn line art priors.
We thus propose LACo, a data-efficient framework whose lightweight adapter supplies these task-specific priors to frozen DINOv2 and Stable Diffusion features: the Line-Color Prior Module (LCPM) encodes segment types indicated by color-guide lines as an inductive bias for data-efficient learning, and the Spatial Prior Module (SPM) restores fine spatial details.
Even with identical foundation features, our adapter outperforms DACoN with only about 2\% of its trainable parameters, and LACo matches the fully trained DACoN using 10\% of the training data on both synthetic and industrial animation.
Code is available at \url{https://github.com/tobby-cpu/LACo_code}.
\end{abstract}

\section{Introduction}
\label{sec:intro}
In cel animation, line art colorization is a critical stage of the production pipeline.
After keyframes and in-between frames are drawn, they are cleaned up into line art that serves as the input to the colorization stage \cite{12}.
In addition to normal lines in black, artists draw color-guide lines on the line art, using red, blue, and green lines to mark highlights, shadows, and special instructions, respectively \cite{4, 14}.
During colorization, animators fill each line-enclosed segment with a digital paint bucket tool: keyframes are colorized according to a predetermined color design sheet, while in-between frames are colorized with reference to the colorized keyframes.
This workflow imposes two strict industrial constraints: each segment must be uniformly filled with a single color, and this color must be strictly drawn from a predefined palette \cite{1, 3}.
\begin{figure*}[t]
  \centering
  \includegraphics[width=\textwidth]{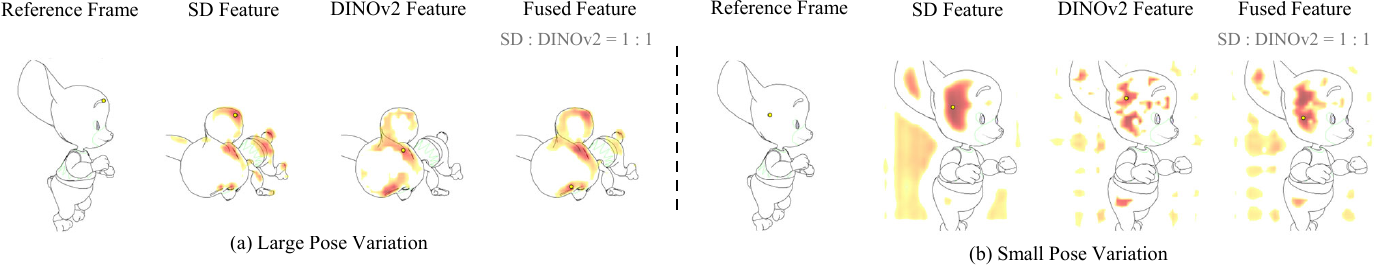}
  \caption{Complementarity of frozen Stable Diffusion (SD) and DINOv2 features under (a) large and (b) small pose variations. Even with equal-weight concatenation, the fused features combine the strengths of both. Heatmaps show the similarity of a reference query point on the target frame.}
  \label{fig:correspondence}
\end{figure*}
Moreover, colors must be correctly assigned even when characters undergo deformation or occlusion, or when the layout of segments changes.
Although industry-standard software such as RETAS and Clip Studio Paint provides partial automation, frame-by-frame colorization still requires substantial manual effort and remains a major bottleneck in the production pipeline.

Existing automatic colorization methods can be broadly divided into two categories:\ pixel-based methods and segment-based methods.
Pixel-based methods \cite{13, 15, 16, 18} can produce seemingly pleasing results, but often violate production requirements, as colors bleed across line boundaries into adjacent segments and the constraint of a discrete palette is weak or absent.

In contrast, segment-based methods estimate the similarity of each segment between the reference and target frames and directly propagate the colors of reference segments to target segments, thereby naturally satisfying the above constraints.
Prior segment-based methods \cite{1, 4, 5} employ CNNs as feature extractors and aggregate segment features with a Multiplex Transformer.
While these methods perform well on consecutive frames, they degrade under large deformations, which recent methods \cite{2, 29} alleviate by adopting frozen visual foundation models as backbones.
Represented by DACoN \cite{2}, they additionally train a U-Net from scratch to learn line art knowledge, which is fused with the frozen features.

However, these methods use frozen visual foundation models inefficiently: while such models can be adapted with only a few training samples and trainable parameters \cite{39}, existing foundation-model-based methods exploit neither.
First, they are data inefficient, with accuracy dropping substantially when only a few frames are available for training (\cref{fig:teaser}).
Yet limited training data are typical in early-stage production, since large-scale data are hard to collect due to copyright and may not transfer across drawing styles \cite{14}.
Second, they are parameter inefficient, training a heavy U-Net from scratch alongside the frozen visual foundation model, even though the frozen features already provide general correspondence.

To address this, we analyze what frozen features lack for line art matching and identify two kinds of line art priors.
First, they cannot recognize the segment types indicated by color-guide lines, which are defined by production convention rather than learned from natural images.
Second, they lack fine spatial details, which are lost in their low-resolution features \cite{7, 42}.
To this end, we propose LACo, a data-efficient framework for animation line art colorization.
While DINOv2 and Stable Diffusion (SD) are known to complement each other on natural images \cite{8}, we verify that this complementarity also holds for line art segment matching: fusing them outperforms either feature alone on both consecutive frames with small deformations and keyframes with large ones (\cref{tab:zeroshot} and \cref{fig:correspondence}).
LACo therefore fuses the two frozen features and modulates the fused features with two prior modules:
the Line-Color Prior Module (LCPM) explicitly encodes the color-guide lines into segment-level line-color priors, and the Spatial Prior Module (SPM) further restores the missing spatial details.
By supplying only these missing priors, LACo addresses both the data and parameter inefficiencies of prior methods.
Our contributions are summarized as follows:
\begin{itemize}[leftmargin=*, topsep=0pt, itemsep=2pt]
    \item We present LACo, a data-efficient line art colorization framework combining complementary DINOv2 and SD features with a lightweight adapter, achieving SOTA performance with large gains under limited training data on both synthetic and industrial animation.

    \item We introduce a lightweight adapter that supplies line-color and spatial priors to frozen foundation features, outperforming DACoN with identical backbones while reducing trainable parameters and training memory.

    \item We show that color-guide lines, a production convention, provide an effective inductive bias when explicitly encoded, with larger gains in low-data regimes and benefits that extend to DACoN across foundation backbones.
\end{itemize}

\section{Related Work}
\label{sec:related}

\subsection{Pixel-based Line Art Colorization}
Pixel-based line art colorization methods operate by predicting colors on a pixel-by-pixel basis to convert line art into colored animation frames.
They support diverse forms of guidance, including text \cite{30, 31, 32}, scribbles \cite{35, 34, 31, 33}, and colorized references \cite{13, 15, 16, 17, 18}, and their visual quality has steadily improved as the underlying models evolved from CNNs and GANs to diffusion models.
However, pixel-wise generation cannot guarantee that each segment is filled with a single color from the predefined palette, making these methods difficult to deploy in actual production pipelines.
\subsection{Segment-based Line Art Colorization}
Segment-based approaches take each line-enclosed segment as their basic processing unit.
Early graph-based methods \cite{19, 20, 21, 22} match segments as graph nodes by shape and spatial consistency, which becomes computationally expensive as the number of segments grows.

Feature matching-based methods instead learn deep segment features.
AnT \cite{1} aggregates CNN segment features with a Multiplex Transformer, and BasicPBC \cite{3, 4} adopts an optical flow-based coarse-to-fine pipeline and leverages color design sheets for keyframes.
Feng \etal~\cite{5} introduce gated score fusion and multi-scale matching for long sequences.
Despite such progress, their CNN features lack the semantic matching ability of visual foundation models, and thus degrade under large deformations.
DACoN \cite{2} therefore adopts frozen DINOv2 features, and TopoColor \cite{29} builds on DACoN and aggregates adjacent segments on a topology-aware segment graph.
PeCA \cite{36} refines segment matching at test time with palette and temporal context, without additional training.
Nevertheless, both additionally train a heavy U-Net from scratch to learn line art knowledge, and their accuracy drops substantially under limited training data.

\subsection{Visual Foundation Models}
Modern visual foundation models, such as DINOv2 \cite{43} and diffusion models \cite{44}, have demonstrated strong capabilities in semantic correspondence tasks \cite{8, 23, 24}.
DINOv2 provides sparse but accurate matches, whereas SD has a strong sense of spatial layout and generates smooth but sometimes inaccurate correspondences~\cite{8}.
Consequently, these two representations effectively complement one another \cite{8, 9, 10}.
However, deep features often sacrifice spatial resolution for semantic quality~\cite{42}.
DINOv2 lacks spatial granularity due to its low-resolution patch grid~\cite{7}, and even the fused features remain too coarse for precise matching~\cite{8}, which is crucial for line art, where segments are delineated by thin lines.
Moreover, as they learn semantics from natural images, they cannot perceive production-defined segment attributes such as shadows and highlights.

\section{Method}
\label{sec:method}

\begin{figure*}[t]
  \centering
  \includegraphics[width=\linewidth]{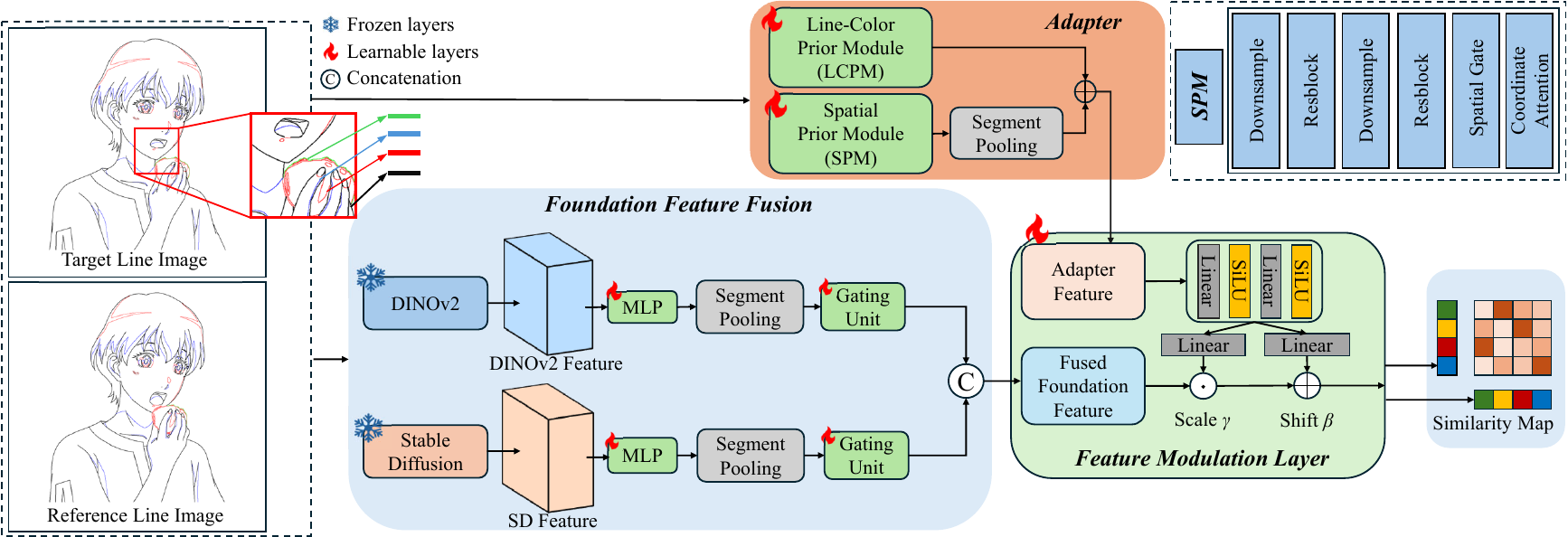}
  \caption{Overview of LACo. Reference and target line art share all modules.
  Frozen DINOv2 and Stable Diffusion (SD) features are pooled into segments and fused by a gating unit.
  In the adapter, LCPM encodes the color-guide lines (inset) into line-color priors and SPM (top right) extracts high-frequency spatial priors; their sum modulates the fused features via a segment-wise affine transformation.
  Reference colors are then propagated to target segments based on their cosine similarity matrix.
  \copyright Junpei Inuzuka, IMAGICA INFOS/Restaurant to Another World 2 Project.}
  \label{fig:feature_overflow}
\end{figure*}

Given $K$ reference line art images $L_k \in \mathbb{R}^{H \times W \times 3}$ ($k \in \{1, 2, \dots, K\}$) and a target line art image $L_t \in \mathbb{R}^{H \times W \times 3}$, the lines partition each image into line-enclosed segments, yielding $M_k$ segments for $L_k$ and $N$ segments for $L_t$.
Each line art image is an RGB image that retains the color-guide lines drawn by artists.
The total number of segments across all reference images is defined as $M = \sum_{k=1}^K M_k$.
Each reference segment is assigned one of $C$ palette colors, and we denote the color labels of all reference segments as $\mathbf{Y}^r$.
Our goal is to predict the color probabilities $\hat{\mathbf{Y}}^t$ of the target segments, from which the color of each target segment is determined.

\subsection{Overall Architecture}
LACo consists of two parts (\cref{fig:feature_overflow}): frozen foundation models provide low-frequency semantics as the primary representation for matching, and a lightweight adapter supplements the information that the foundation models lack.
The adapter contains two prior modules and a feature modulation layer: (1) a Line-Color Prior Module (LCPM), which encodes color-guide lines into segment-level line-color priors; (2) a Spatial Prior Module (SPM), which extracts from the raw line art the high-frequency spatial priors missing in the foundation models; and (3) a feature modulation layer, which uses the outputs of LCPM and SPM to modulate the features of the foundation models.
\paragraph{Foundation Feature Fusion.} Building on the complementarity of SD and DINOv2, we use frozen foundation model features as the primary representation for matching.
Specifically, we extract the last-layer token features of DINOv2 for each image.
For SD, each line art image $L \in \{L_k, L_t\}$ is first encoded into the latent space by the VAE encoder $\mathcal{E}$, perturbed with Gaussian noise at a fixed timestep $s$, and then fed into the denoising U-Net $\epsilon_\theta$ together with the text embedding $\mathbf{c}$ for a single forward pass, from which we collect the features $\{\mathbf{f}^l\}$ of all upsampling layers:
\begin{equation}
  \mathbf{z}_s = \sqrt{\bar{\alpha}_s}\,\mathcal{E}(L) + \sqrt{1-\bar{\alpha}_s}\,\boldsymbol{\epsilon},\;\;\{\mathbf{f}^l\} = \epsilon_\theta(\mathbf{z}_s, s, \mathbf{c})
  \label{eq:sdfeat}
\end{equation}
where $\boldsymbol{\epsilon} \sim \mathcal{N}(\mathbf{0}, \mathbf{I})$ and $\bar{\alpha}_s$ is the noise schedule coefficient.
We project the two features into a low-dimensional space with lightweight MLPs, which simultaneously aggregate the multi-layer SD features.
The resulting pixel-level features are denoted as $\mathbf{F}_{\mathrm{dino}}, \mathbf{F}_{\mathrm{sd}} \in \mathbb{R}^{H \times W \times D}$.
To exploit their complementary strengths (\cref{tab:zeroshot,fig:correspondence}), we first apply segment pooling $\mathcal{P}(\cdot)$ to average each feature within every segment mask.
Rather than fixing the relative weight of the two features as in \cite{8}, we adopt a simple gated fusion: a lightweight gating unit predicts channel-wise weights of the two features for each segment, and the weighted features are concatenated to obtain the segment-level foundation features $\mathbf{F}_{\mathrm{fuse}}^k \in \mathbb{R}^{M_k \times D_f}$ and $\mathbf{F}_{\mathrm{fuse}}^t \in \mathbb{R}^{N \times D_f}$.
\paragraph{Line-Color Prior Module.} Color-guide lines directly indicate the type of each segment, \eg, shadow or highlight (\cref{fig:teaser}); rather than learning this type implicitly from pixels, LCPM encodes it explicitly, constraining the space of plausible correspondences.
Since color-guide lines are shared by adjacent segments and often mixed along one contour, a segment's type cannot be determined from its boundary alone; we therefore encode the color composition of each boundary as a prior and let the network resolve the ambiguity.
For each line-enclosed segment, we compute the length proportion of differently colored lines along its contour boundary.
Accordingly, a four-dimensional color-guide descriptor $\mathbf{h}_n$ is constructed for the $n$-th segment:
\begin{equation}
  \mathbf{h}_n = [w_n^1, w_n^2, w_n^3, w_n^4]^\top
  \label{eq:colorguideline}
\end{equation}
where the elements represent the perimeter proportions of black, blue, red, and green lines, respectively, subject to $\sum_{i=1}^{4} w_n^i = 1$.
An MLP encoder $\mathcal{E}_{\mathrm{c}}$ then encodes these low-dimensional vectors, projecting them into the same $D_a$-dimensional space as the spatial prior features.
This yields the line-color prior features, denoted as $\mathbf{F}_{\mathrm{c}}^k \in \mathbb{R}^{M_k \times D_a}$ for the reference frame and $\mathbf{F}_{\mathrm{c}}^t \in \mathbb{R}^{N \times D_a}$ for the target frame.
Since the descriptor records only the line colors along each boundary without hard-coding their meanings, LCPM is not tied to a specific convention: the meaning of each line color is learned from data, and additional line colors can be supported by simply extending the descriptor dimension.
\paragraph{Spatial Prior Module.} Existing studies have shown that foundation models lack spatial resolution for dense prediction \cite{7, 42}, which is crucial for line art.
To this end, SPM employs a lightweight encoder $\mathcal{E}_{\mathrm{s}}$ that extracts high-frequency spatial features directly from the raw line art.
It consists of two residual blocks for feature extraction and two downsampling blocks for changing the feature resolution.
To retain more high-frequency information from the raw line art, we use the pixel unshuffle \cite{28} operation for downsampling.
After a spatial gate that suppresses responses from the blank background, we apply coordinate attention \cite{38}, which aggregates features along the horizontal and vertical directions separately, capturing long-range dependencies while preserving precise positional information.
To align with the segment-level foundation features, the resulting feature maps are aggregated by the same segment pooling $\mathcal{P}$, yielding the segment-level spatial prior features $\mathbf{F}_{\mathrm{s}}^k \in \mathbb{R}^{M_k \times D_a}$ and $\mathbf{F}_{\mathrm{s}}^t \in \mathbb{R}^{N \times D_a}$.
We then sum the line-color and spatial prior features element-wise to obtain the adapter features $\mathbf{F}_a^k$ and $\mathbf{F}_a^t$.
\paragraph{Feature Modulation.} We adopt segment-wise affine modulation to inject the adapter features $\mathbf{F}_a$ into the foundation features.
Specifically, the adapter features $\mathbf{F}_a^k$ are fed into an MLP $\boldsymbol{\Phi}$, which consists of two Linear--SiLU layers followed by two linear heads.
The two heads produce the scale parameters $\gamma^k$ and shift parameters $\beta^k$, both in $\mathbb{R}^{M_k \times D_f}$, which are applied element-wise to the segment-level foundation features $\mathbf{F}_{\mathrm{fuse}}^k$, yielding the final reference features $\mathbf{F}^k$ used for matching:
\begin{equation}
  \mathbf{F}^k = \gamma^k \odot \mathbf{F}_{\mathrm{fuse}}^k + \beta^k, \quad (\gamma^k, \beta^k) = \boldsymbol{\Phi}(\mathbf{F}_a^k)
  \label{eq:modulation}
\end{equation}
The target features $\mathbf{F}^t$ are obtained in the same manner, with $\boldsymbol{\Phi}$ shared between the reference and target frames.
\paragraph{Segment Correspondence and Color Propagation.}
The reference features of all $K$ reference frames are concatenated along the segment dimension into $\mathbf{F}^r = [\mathbf{F}^1; \dots; \mathbf{F}^K] \in \mathbb{R}^{M \times D_f}$, with the corresponding color labels $\mathbf{Y}^r$; the single-reference case is recovered when $K = 1$.
We then compute the cosine similarity between every reference segment and every target segment to form a similarity matrix $\widehat{\mathbf{S}} \in \mathbb{R}^{M \times N}$.
For each target segment, the similarities are normalized over all reference segments by a softmax with temperature $\tau=0.1$, and the colors of the reference segments are aggregated accordingly to obtain the color probabilities:
\begin{equation}
    \hat{\mathbf{Y}}^t = \operatorname{softmax}\big(\widehat{\mathbf{S}}^{\top} / \tau\big)\, \mathbf{Y}^r.
    \label{eq:colorpropagation}
\end{equation}
Finally, the predicted color of the $n$-th target segment is $\hat{c}_n = \arg\max_{c} \hat{Y}^t_{n,c}$.

\subsection{Loss Functions}
\paragraph{Cross-Entropy Loss.} Since real production data provide only segment colors without segment ID correspondences, we use only color labels for supervision, keeping the training setting consistent with industrial scenarios: we supervise $\hat{\mathbf{Y}}^t$ with the standard cross-entropy loss $\mathcal{L}_{\mathrm{ce}}$.
\paragraph{Feature Consistency Loss.} While injecting line art information, feature modulation may also cause the representation to drift away from the pre-trained representation.
To preserve the matching ability of the frozen features, we adopt the feature consistency loss proposed in DACoN \cite{2}.
Specifically, let $\widehat{\mathbf{S}}, \widehat{\mathbf{S}}' \in \mathbb{R}^{M \times N}$ denote the similarity matrices between the reference and target frames, computed from the modulated features $\mathbf{F}$ and the unmodulated foundation features $\mathbf{F}_{\mathrm{fuse}}$, respectively.
We formulate a regularization term as the mean absolute error between the two similarity matrices:
\begin{equation}
    \mathcal{L}_{\mathrm{fc}} = \frac{1}{MN} \sum_{m=1}^{M} \sum_{n=1}^{N} \big| \widehat{S}_{m,n} - \widehat{S}'_{m,n} \big|.
    \label{eq:featureconsistency}
\end{equation}
The overall objective is the weighted sum of the two losses:
\begin{equation}
    \mathcal{L}_{\mathrm{final}} = \lambda_{\mathrm{ce}} \mathcal{L}_{\mathrm{ce}} + \lambda_{\mathrm{fc}} \mathcal{L}_{\mathrm{fc}}.
    \label{eq:finalloss}
\end{equation}
In our experiments, we set $\lambda_{\mathrm{ce}} = 1$ and $\lambda_{\mathrm{fc}} = 0.2$.

\section{Experiments}
\label{sec:experiments}
\begin{figure*}[t]
  \centering
  \includegraphics[width=\linewidth]{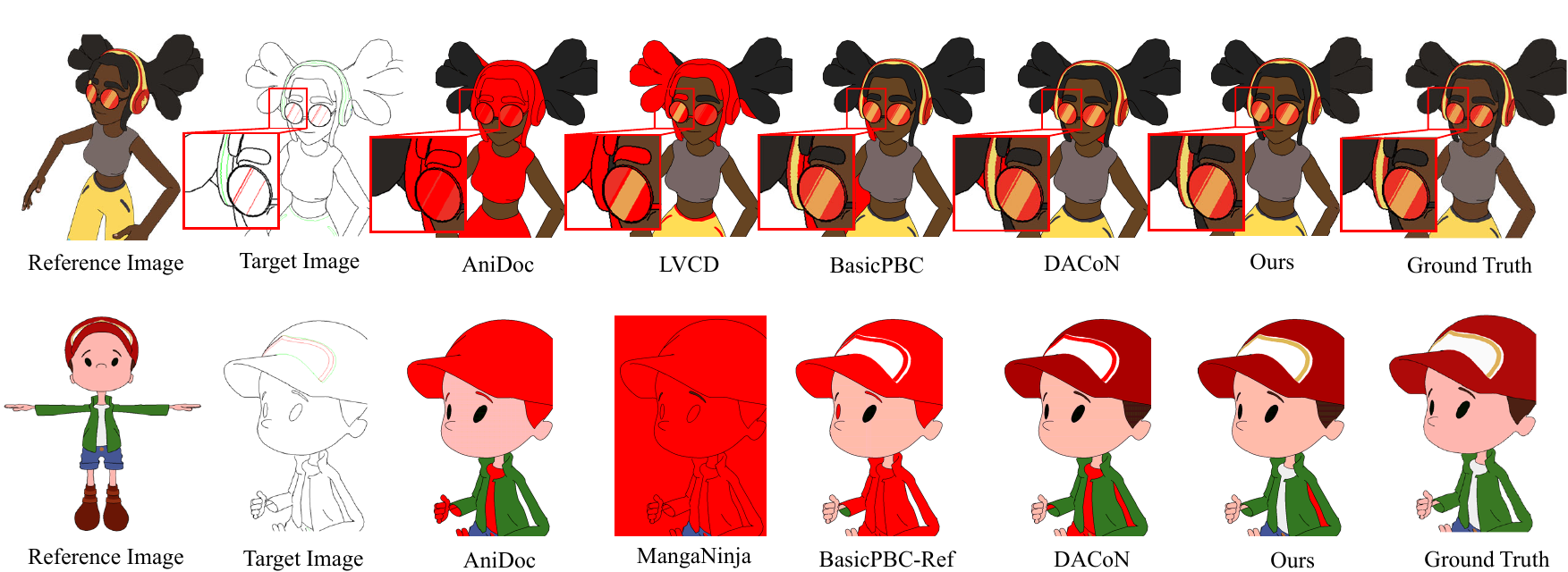}
  \caption{Visual comparison of consecutive frame (top) and keyframe (bottom) colorization on the PaintBucket-Character Dataset. All models are trained on this dataset with 100\% (top) or 1\% (bottom) of the training data. Mislabeled segments are shown in red.}
  \label{fig:consecutive}
\end{figure*}

\begin{table*}[t]
  \centering
  \caption{Quantitative comparison of consecutive frame and keyframe colorization on the PaintBucket-Character Dataset. Acc and Acc-Thresh denote segment-wise accuracy, reflecting the manual correction effort, where segments smaller than 10 pixels are ignored in Acc-Thresh. Pix-Acc, Pix-F-Acc, and Pix-B-MIoU denote pixel-wise accuracy, foreground pixel-wise accuracy, and background MIoU, reflecting visual quality. $^\dagger$BasicPBC-Ref is used for keyframe colorization. Ours (w/o LCPM) removes LCPM but keeps the color-guide lines in the input, and Ours (Mono) further converts all lines to black. ``--'' denotes not applicable or unavailable.}
  \label{tab:quantitative_comparison_dual}
  \label{tab:keyframe_colorization}
  \resizebox{\textwidth}{!}{
  \begin{tabular}{llcccccccccc}
    \midrule
    \multirow{2}{*}{Data Ratio} & \multirow{2}{*}{Method} &
    \multicolumn{5}{c}{Consecutive Frame} &
    \multicolumn{5}{c}{Keyframe} \\
    \cmidrule(lr){3-7} \cmidrule(l){8-12}
    & & Acc & Acc-Thresh & Pix-Acc & Pix-F-Acc & Pix-B-MIoU
      & Acc & Acc-Thresh & Pix-Acc & Pix-F-Acc & Pix-B-MIoU \\
    \midrule
    \multirow{3}{*}{Pre-trained} & MangaNinja & -- & -- & -- & -- & -- & 15.39 & 17.46 & 7.85 & 31.36 & 0.01 \\
     & AniDoc & 31.20 & 36.36 & 92.01 & 70.68 & 96.03 & 23.98 & 27.06 & 78.71 & 50.25 & 86.64 \\
     & LVCD & 35.78 & 42.28 & 75.37 & 85.00 & 71.35 & -- & -- & -- & -- & -- \\
    \midrule
    \multirow{6}{*}{1\%} & BasicPBC$^\dagger$ & 78.63 & 83.13 & 97.88 & 94.81 & 98.19 & 36.66 & 39.16 & 85.57 & 52.90 & 95.14 \\
     & DACoN & 80.35 & 84.26 & 99.04 & 97.25 & 99.56 & 56.91 & 61.27 & 93.97 & 83.35 & 98.07 \\
    \cmidrule(lr){2-2} \cmidrule(lr){3-7} \cmidrule(l){8-12}
     & Ours (w/o SPM) & 82.58 & 86.28 & 99.25 & 97.83 & 99.61 & 64.53 & 69.15 & 95.78 & 88.12 & 98.05 \\
     & Ours (w/o LCPM) & 81.25 & 85.50 & 99.17 & 97.59 & 99.63 & 58.81 & 64.01 & 95.54 & 87.26 & 98.10 \\
     & Ours (Mono) & 80.93 & 85.14 & 99.14 & 97.52 & 99.63 & 57.85 & 62.94 & 95.46 & 87.07 & 98.25 \\
     & Ours & \textbf{83.46} & \textbf{87.12} & \textbf{99.29} & \textbf{97.94} & \textbf{99.65} & \textbf{65.25} & \textbf{70.03} & \textbf{96.41} & \textbf{89.83} & \textbf{98.32} \\
    \midrule
    \multirow{6}{*}{10\%} & BasicPBC$^\dagger$ & 78.97 & 83.09 & 97.94 & 94.66 & 98.21 & 39.61 & 41.99 & 88.68 & 62.63 & 94.97 \\
     & DACoN & 83.01 & 86.73 & 99.17 & 97.69 & 99.61 & 63.05 & 67.58 & 95.43 & 87.07 & 98.85 \\
    \cmidrule(lr){2-2} \cmidrule(lr){3-7} \cmidrule(l){8-12}
     & Ours (w/o SPM) & 84.46 & 88.07 & 99.31 & 98.10 & 99.64 & 67.26 & 71.98 & 96.72 & 90.40 & \textbf{99.05} \\
     & Ours (w/o LCPM) & 83.79 & 87.68 & 99.29 & 98.02 & 99.63 & 62.91 & 67.86 & 96.23 & 89.24 & 98.75 \\
     & Ours (Mono) & 83.54 & 87.41 & 99.25 & 97.91 & \textbf{99.65} & 62.34 & 67.13 & 96.11 & 88.99 & 98.82 \\
     & Ours & \textbf{85.30} & \textbf{88.84} & \textbf{99.34} & \textbf{98.17} & 99.64 & \textbf{68.28} & \textbf{72.80} & \textbf{96.80} & \textbf{90.74} & 98.73 \\
    \midrule
    \multirow{7}{*}{100\%} & BasicPBC$^\dagger$ & 82.66 & 87.26 & 99.05 & 97.24 & 99.48 & 52.54 & 56.72 & 90.53 & 72.34 & 94.57 \\
     & DACoN & 84.76 & 88.23 & 99.27 & 97.97 & 99.63 & 67.87 & 72.58 & 96.99 & 91.00 & 99.08 \\
     & TopoColor & 85.45 & 89.16 & 99.38 & 98.30 & 99.66 & -- & -- & -- & -- & -- \\
    \cmidrule(lr){2-2} \cmidrule(lr){3-7} \cmidrule(l){8-12}
     & Ours (w/o SPM) & 85.72 & 89.20 & 99.40 & 98.28 & \textbf{99.72} & 69.28 & 74.23 & 97.15 & 91.61 & 99.37 \\
     & Ours (w/o LCPM) & 85.50 & 89.30 & 99.35 & 98.18 & 99.67 & 68.75 & 73.93 & 96.62 & 90.11 & 99.00 \\
     & Ours (Mono) & 84.59 & 88.46 & 99.29 & 98.00 & 99.59 & 65.61 & 70.81 & 96.40 & 89.48 & 99.00 \\
     & Ours & \textbf{86.44} & \textbf{89.78} & \textbf{99.41} & \textbf{98.40} & 99.71 & \textbf{70.03} & \textbf{75.02} & \textbf{97.16} & \textbf{91.95} & \textbf{99.37} \\
    \midrule
  \end{tabular}
  }
\end{table*}

\begin{figure*}[t]
  \centering
  \includegraphics[width=\textwidth]{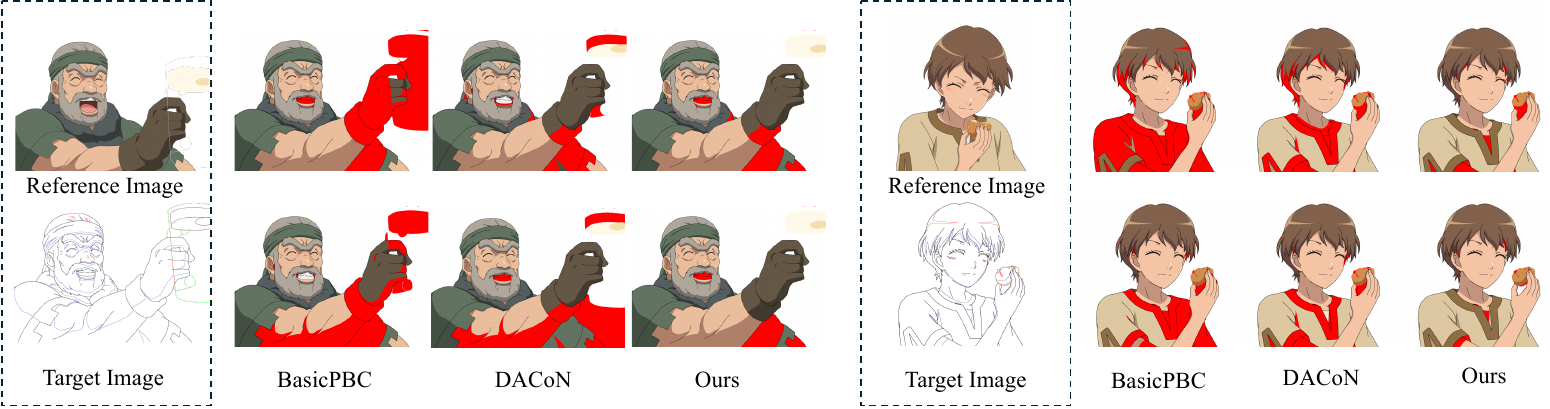}
  \caption{Visual comparison of cross-dataset colorization on the Industrial Animation Dataset. All models are trained on the PaintBucket-Character Dataset with 1\% (top) or 100\% (bottom) of the training data.
  \copyright Junpei Inuzuka, IMAGICA INFOS/Restaurant to Another World 2 Project.}
  \label{fig:real_image}
\end{figure*}

\subsection{Datasets and Metrics}
\label{sec:datasets}
We use the PaintBucket-Character Dataset~\cite{3, 4}, whose 3D-rendered set contains 22 characters performing five actions under three camera views.
The training set consists of 11,345 frames from 12 characters and the test set contains 3,000 frames from the remaining 10 characters, with resolutions of $1920 \times 1920$ and $1024 \times 1024$, respectively.
Its line art provides color-guide lines close to those in real production~\cite{4}.
To simulate early-stage production, we also train all segment-based models on the first 1\% and 10\% of frames of each character.

To evaluate on real production data, we further collect an Industrial Animation Dataset, used with permission from a Japanese animation studio, containing 200 frames of 15 characters from three animated series at $1024 \times 1024$, with color-guide lines drawn by artists.
We test the above models directly on it (\cref{tab:cross_dataset}, left), and also train models on the first 2 or all 20 frames of one character and test them on the remaining 14 characters (\cref{tab:real_data_training}, right).
On both datasets, all methods take the same line art with color-guide lines as input for a fair comparison.

Following~\cite{4, 2}, we report segment-wise accuracy (Acc and Acc-Thresh, which ignores segments smaller than 10 pixels) and pixel-wise metrics (Pix-Acc, Pix-F-Acc, and Pix-B-MIoU).
Since artists refill mislabeled segments one by one, segment-wise accuracy reflects the manual correction cost, whereas pixel-wise metrics measure visual quality~\cite{2}.
We thus report only segment-wise accuracy on the Industrial Animation Dataset.

\subsection{Implementation Details}
\label{sec:implementation}
We train our model for 5 epochs (about 3 hours) on a single NVIDIA GH200 GPU (96\,GB) with a batch size of 2, using the Adam optimizer with a learning rate of $1 \times 10^{-4}$.
For foundation feature fusion, the dimensions of both SD and DINOv2 features are reduced to 128 by MLPs, resulting in a concatenated feature dimension of 256.
The adapter features output by LCPM and SPM have $D_a = 64$ dimensions, and the modulated features keep the dimension of $D_f = 256$.
We use the officially released pre-trained DINOv2 ViT-L/14 and Stable Diffusion 2.1, both kept frozen during training.
The input resolution is set to $518 \times 518$ for DINOv2, $768 \times 768$ for SD, and $1024 \times 1024$ for the adapter, while the segment masks are kept at their original resolution during training.
For SD, we extract features at timestep $s=150$ and use ``a photo of line art animation character'' as the text prompt.
All reported results of our method are averaged over three runs with different random seeds.

\subsection{Comparison with Previous Methods}
\label{sec:comparison}
Following DACoN, we use a single model for both keyframe and consecutive frame colorization.\paragraph{Baseline Methods.} For segment-based methods, we compare with the state-of-the-art methods BasicPBC \cite{4}, DACoN \cite{2}, and TopoColor \cite{29}.
\begin{table}[t]
  \centering
  \caption{Consecutive frame colorization on the Industrial Animation Dataset. Left: cross-dataset generalization from synthetic to industrial line art. Right: a practical production scenario, where models are trained on only a few colorized frames.}
  \label{tab:cross_dataset}
  \label{tab:real_data_training}
  \setlength{\tabcolsep}{3pt}
  \resizebox{\linewidth}{!}{
  \begin{tabular}{lcccccccccc}
    \midrule
    \multirow{4}{*}{Method} & \multicolumn{10}{c}{Tested on Industrial Animation Dataset} \\
    \cmidrule(l){2-11}
    & \multicolumn{6}{c}{\begin{tabular}{@{}c@{}}Trained on\\PaintBucket-Character\end{tabular}} & \multicolumn{4}{c}{\begin{tabular}{@{}c@{}}Trained on one\\industrial character\end{tabular}} \\
    \cmidrule(lr){2-7} \cmidrule(l){8-11}
    & \multicolumn{2}{c}{1\%} & \multicolumn{2}{c}{10\%} & \multicolumn{2}{c}{100\%} & \multicolumn{2}{c}{2 frames} & \multicolumn{2}{c}{20 frames} \\
    \cmidrule(lr){2-3} \cmidrule(lr){4-5} \cmidrule(lr){6-7} \cmidrule(lr){8-9} \cmidrule(l){10-11}
    & Acc & Acc-Thresh & Acc & Acc-Thresh & Acc & Acc-Thresh & Acc & Acc-Thresh & Acc & Acc-Thresh \\
    \cmidrule(r){1-1} \cmidrule(lr){2-3} \cmidrule(lr){4-5} \cmidrule(lr){6-7} \cmidrule(lr){8-9} \cmidrule(l){10-11}
    BasicPBC & 77.46 & 86.29 & 77.88 & 84.69 & 83.45 & 89.70 & -- & -- & -- & -- \\
    DACoN & 74.37 & 79.00 & 78.75 & 82.60 & 80.43 & 84.27 & 68.34 & 75.15 & 73.23 & 78.54 \\
    \cmidrule(r){1-1} \cmidrule(lr){2-3} \cmidrule(lr){4-5} \cmidrule(lr){6-7} \cmidrule(lr){8-9} \cmidrule(l){10-11}
    Ours (w/o SPM) & 82.25 & 86.62 & 83.91 & 87.71 & 84.27 & 88.64 & 79.45 & 83.38 & 81.67 & 85.55 \\
    Ours (w/o LCPM) & 80.79 & 86.76 & 84.00 & 89.37 & 84.99 & \textbf{90.10} & 68.09 & 75.59 & 76.55 & 82.77 \\
    Ours (Mono) & 80.22 & 86.31 & 83.33 & 89.17 & 84.64 & 88.40 & 67.49 & 75.26 & 75.65 & 81.76 \\
    Ours & \textbf{83.77} & \textbf{88.42} & \textbf{85.20} & \textbf{89.39} & \textbf{85.71} & 89.72 & \textbf{80.17} & \textbf{84.76} & \textbf{82.30} & \textbf{87.00} \\
    \midrule
  \end{tabular}
  }
\end{table}
Since the code of TopoColor is not publicly available, we use its reported results under the full-data setting and compare only with BasicPBC and DACoN elsewhere.
For these two methods, we use their official pre-trained weights under the full-data setting, and retrain them on the same subsets with their official code and default hyperparameters under the limited-data settings (BasicPBC-Ref \cite{3} for keyframe colorization).
For recent pixel-based colorization methods, we use their official pre-trained weights and evaluate LVCD \cite{15} and AniDoc \cite{13} on consecutive frame colorization, and MangaNinja \cite{16} and AniDoc on keyframe colorization.
For segment-level evaluation, we resize their outputs to the original resolution, map each pixel to its nearest color in the reference image, and fill each segment with its most frequent color.
\paragraph{Consecutive Frame Colorization.} Following \cite{4, 2}, for each target frame, its preceding frame with ground-truth colors serves as the reference.
As shown in \cref{tab:quantitative_comparison_dual}, all segment-based methods degrade as the training data decrease, whereas our method outperforms existing methods on most metrics at all data scales, with particularly large gains under limited training data.
As shown in the top row of \cref{fig:consecutive}, even with post-processing, pixel-based colorization methods consistently underperform, exhibiting a significant performance gap compared with segment-based methods.
For segment-based methods, adjacent and small segments are highly entangled in the feature maps, which easily leads to color bleeding; in contrast, our method accurately distinguishes them.
Moreover, when colorizing the transitional frames of each sequence with its first and last keyframes as references~\cite{5}, our method also surpasses existing results without any dedicated design for temporal consistency (see \cref{sec:supp_sequence}).
\begin{figure}[t]
  \centering
  \includegraphics[width=\linewidth]{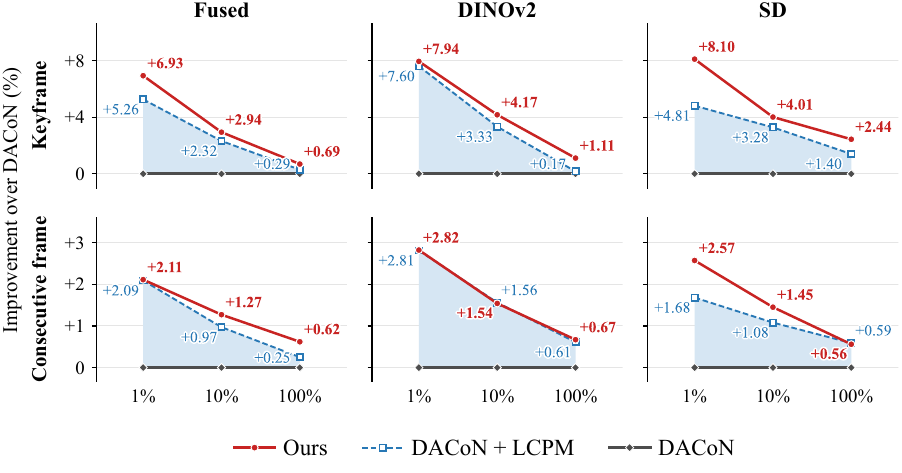}
  \caption{Accuracy (Acc) improvement over DACoN with different frozen foundation features. Simply adding LCPM to DACoN (DACoN + LCPM) yields larger gains under limited training data, showing that LCPM effectively improves data efficiency.}
  \label{fig:backbone_gain}
\end{figure}
\begin{table*}[t]
  \centering
  \caption{Acc, Acc-Thresh, trainable parameters, and peak training memory with different frozen foundation features. ``Zero-shot'' denotes matching with the frozen features without training, and ``Fused'' denotes fusing DINOv2 and SD features, by equal-weight concatenation for zero-shot matching and by the same gated fusion for DACoN and Ours. Full results under all five metrics are provided in \cref{tab:supp_backbone_full}.}
  \label{tab:backbone}
  \label{tab:zeroshot}
  \setlength{\tabcolsep}{3pt}
  \resizebox{\textwidth}{!}{
  \begin{tabular}{llcccccccccccccccccc}
    \midrule
    \multirow{3}{*}{Features} & \multirow{3}{*}{Method} &
    \multicolumn{8}{c}{Keyframe} & \multicolumn{8}{c}{Consecutive Frame} &
    \multirow{3}{*}{\shortstack{Params\\(M)}} & \multirow{3}{*}{\shortstack{Train Mem.\\(GB)}} \\
    \cmidrule(lr){3-10} \cmidrule(lr){11-18}
    & & \multicolumn{2}{c}{Zero-shot} & \multicolumn{2}{c}{1\%} & \multicolumn{2}{c}{10\%} & \multicolumn{2}{c}{100\%} & \multicolumn{2}{c}{Zero-shot} &\multicolumn{2}{c}{1\%} & \multicolumn{2}{c}{10\%} & \multicolumn{2}{c}{100\%} & & \\
    \cmidrule(lr){3-4} \cmidrule(lr){5-6} \cmidrule(lr){7-8} \cmidrule(lr){9-10} \cmidrule(lr){11-12} \cmidrule(lr){13-14} \cmidrule(lr){15-16} \cmidrule(lr){17-18}
    & & Acc & Acc-Thresh & Acc & Acc-Thresh & Acc & Acc-Thresh & Acc & Acc-Thresh & Acc & Acc-Thresh & Acc & Acc-Thresh & Acc & Acc-Thresh & Acc & Acc-Thresh & & \\
    \cmidrule(r){1-2} \cmidrule(lr){3-10} \cmidrule(lr){11-18} \cmidrule(l){19-20}
    \multirow{2}{*}{DINOv2} & DACoN & \multirow{2}{*}{56.39} & \multirow{2}{*}{60.71} & 56.91 & 61.27 & 63.05 & 67.58 & 67.87 & 72.58 & \multirow{2}{*}{74.01} & \multirow{2}{*}{77.91} & 80.35 & 84.26 & 83.01 & 86.73 & 84.76 & 88.23 & 35.31 & 11.34 \\
     & Ours & & & \textbf{64.85} & \textbf{69.25} & \textbf{67.22} & \textbf{71.68} & \textbf{68.98} & \textbf{73.76} & & & \textbf{83.17} & \textbf{86.61} & \textbf{84.55} & \textbf{87.76} & \textbf{85.43} & \textbf{88.66} & \textbf{0.52} & \textbf{6.45} \\
    \cmidrule(r){1-2} \cmidrule(lr){3-10} \cmidrule(lr){11-18} \cmidrule(l){19-20}
    \multirow{2}{*}{SD} & DACoN & \multirow{2}{*}{47.22} & \multirow{2}{*}{51.03} & 43.18 & 46.49 & 56.24 & 60.57 & 62.50 & 67.15 & \multirow{2}{*}{77.94} & \multirow{2}{*}{82.35} & 78.63 & 82.84 & 82.67 & 86.57 & 84.87 & 88.62 & 34.85 & 12.72 \\
     & Ours & & & \textbf{51.28} & \textbf{55.34} & \textbf{60.25} & \textbf{64.62} & \textbf{64.94} & \textbf{69.63} & & & \textbf{81.20} & \textbf{85.23} & \textbf{84.12} & \textbf{87.78} & \textbf{85.43} & \textbf{89.04} & \textbf{0.49} & \textbf{9.48} \\
    \cmidrule(r){1-2} \cmidrule(lr){3-10} \cmidrule(lr){11-18} \cmidrule(l){19-20}
    \multirow{2}{*}{Fused} & DACoN & \multirow{2}{*}{57.81} & \multirow{2}{*}{62.46} & 58.32 & 62.95 & 65.09 & 69.77 & 69.34 & 74.43 & \multirow{2}{*}{78.89} & \multirow{2}{*}{83.25} & 81.35 & 85.36 & 83.94 & 87.78 & 85.83 & 89.45 & 35.60 & 14.38 \\
     & Ours & & & \textbf{65.25} & \textbf{70.03} & \textbf{68.28} & \textbf{72.80} & \textbf{70.03} & \textbf{75.02} & & & \textbf{83.46} & \textbf{87.12} & \textbf{85.30} & \textbf{88.84} & \textbf{86.44} & \textbf{89.78} & \textbf{0.69} & \textbf{11.09} \\
    \midrule
  \end{tabular}
  }
\end{table*}
\paragraph{Keyframe Colorization.} Following the evaluation protocol of DACoN, we use a single image from the character color design sheet, available only in the PaintBucket-Character Dataset, as the reference.
As shown in \cref{tab:keyframe_colorization}, keyframe colorization exhibits the same trend, and our method again achieves the best overall results.
Results with multiple references and with the test-time framework PeCA \cite{36}, which further improves our keyframe accuracy, are provided in \cref{sec:supp_multiref,sec:supp_peca}.
As shown in the bottom row of \cref{fig:consecutive}, with only 1\% training data, DACoN correctly matches large segments such as the cap and the jacket but mislabels the thin cap trim and jacket lining with the colors of adjacent segments, whereas our method distinguishes them.
Notably, on both tasks, our method performs on par with or better than the fully trained DACoN using only 10\% of the training data.
\paragraph{Evaluation on the Industrial Animation Dataset.} In the cross-dataset setting (\cref{tab:cross_dataset}, left), we directly test the models trained on the PaintBucket-Character Dataset on the Industrial Animation Dataset.
Our method outperforms all baselines at every data ratio, and with only 1\% of the training data, it is already competitive with the baselines trained on the full data.
In contrast, pixel-based methods transfer poorly to industrial line art, falling far below all segment-based methods (see \cref{sec:supp_pixel_industrial}).
As shown in the top row of \cref{fig:real_image}, with only 1\% of the training data, our method still colorizes most segments accurately, whereas the baselines mislabel many of them.

To simulate early-stage production with only a handful of colorized frames~\cite{14}, we further train models directly on industrial data (\cref{tab:real_data_training}, right).
Since these data lack the segment ID annotations required to train BasicPBC, we compare only with DACoN.
Trained on only 2 frames of a single character, our method outperforms DACoN by 11.8\% in Acc and even surpasses DACoN trained on 20 frames.
\paragraph{Comparison under Identical Foundation Features.} To disentangle the contribution of the adapter from that of the foundation features, we feed each of the three frozen features used in our method, \ie, DINOv2, SD, and their fusion, into DACoN, where they are concatenated with its U-Net features and fused by its MLP as in the original design, keeping all other components and configurations unchanged (\cref{tab:backbone}).
Across all three foundation features, our method consistently outperforms DACoN, with larger margins under limited training data, while using only about 2\% of its trainable parameters and lower peak training memory, \ie, the advantage of our adapter is not tied to a specific foundation model.
Fused features remain the best for both DACoN and ours in all settings.

To examine whether LCPM generalizes to other methods, we additionally concatenate its line-color priors before the MLP fusion in DACoN, keeping all other components unchanged (\cref{fig:backbone_gain}).
Across different frozen foundation features, LCPM consistently improves DACoN, with larger gains under limited training data.
This shows that the color-guide lines encoded by LCPM serve as an effective inductive bias beyond our framework, improving the data efficiency of foundation-model-based methods regardless of the underlying foundation model.
\begin{figure}[t]
  \centering
  \includegraphics[width=\linewidth]{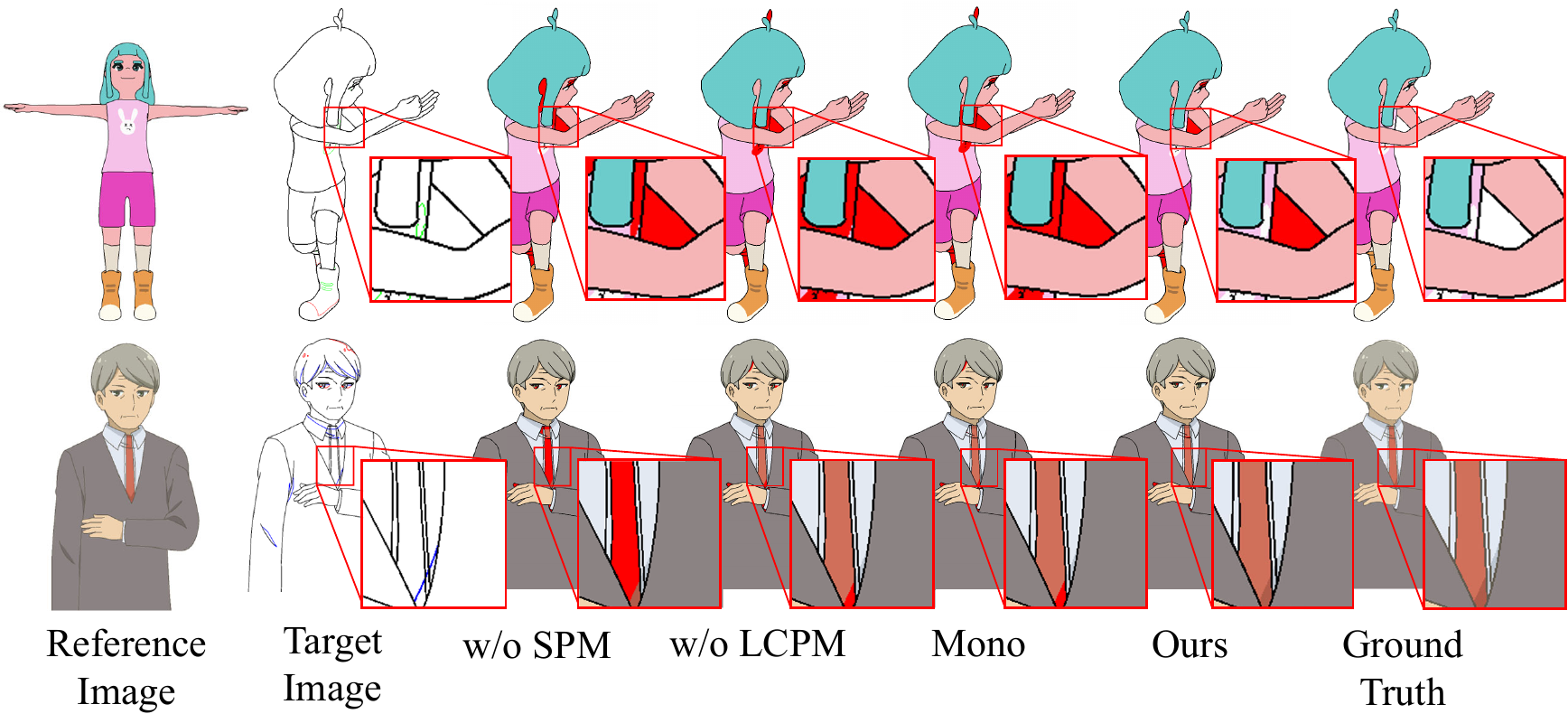}
  \caption{Ablation study of different components in our method. Results are shown for models trained on 1\% of the PaintBucket-Character Dataset. Top: keyframe colorization on the PaintBucket-Character Dataset. Bottom: cross-dataset consecutive frame colorization on the Industrial Animation Dataset.
  \copyright Sui Hutami/Futabasha Publishers Ltd, ``Dungeon People'' Production Committee 2024.}
  \label{fig:ablation}
\end{figure}

\subsection{Ablation Study}
\label{sec:ablation}
To evaluate the effectiveness of each component, we compare the full model with Ours (w/o LCPM), Ours (w/o SPM), and Ours (Mono) in \cref{tab:quantitative_comparison_dual,tab:cross_dataset} and \cref{fig:ablation}.
Feeding color-guide lines as raw pixels brings only marginal gains over Ours (Mono) under limited training data, whereas further adding LCPM brings substantial gains.
This highlights that the segment types indicated by color-guide lines are hard to learn from raw pixels with few samples, but are effectively captured by LCPM, \eg, the rabbit pattern marked by green lines in the top row of \cref{fig:ablation}.

Removing SPM also degrades accuracy, with larger drops in the cross-dataset setting, showing that SPM is particularly beneficial for generalization to industrial line art.
As shown in the bottom row of \cref{fig:ablation}, without SPM, the thin tie is mislabeled, whereas the full model colors it correctly with the fine spatial details supplied by SPM.

\subsection{Limitations}
Although our adapter is lightweight, the memory footprint of our method is dominated by the frozen foundation models, as in DACoN, which may hinder deployment in practical production.
Moreover, integrating SD considerably increases the inference time per frame from 91\,ms with DINOv2 alone to 356\,ms.
When efficiency matters, our DINOv2-only variant offers a faster alternative that still outperforms DACoN (\cref{tab:backbone}).

\section{Conclusion}
\label{sec:conclusion}
This work investigates how to adapt frozen visual foundation models to line art colorization when only a few colorized frames are available.
Rather than learning line art knowledge from scratch, LACo equips them with a lightweight, pluggable adapter that supplies only the missing priors, using color-guide lines as an inductive bias and restoring fine spatial details.
As a result, LACo outperforms existing methods with fewer than 1M trainable parameters, and performs on par with the fully trained DACoN using only 10\% of the data.

Since LCPM also improves the data efficiency of DACoN built on different foundation models, we believe that encoding readily available production conventions as priors is a promising direction for adapting foundation models to specialized domains.

\section*{Acknowledgments}
This work was supported by JST, CRONOS, Japan Grant Number JPMJCS25K1.
Computations were performed on the supercomputer Miyabi at the Joint Center for Advanced High Performance Computing (JCAHPC).

\section*{LLM Usage Statement}
\label{sec:LLM}
The authors take full responsibility for all submitted content.
We used Claude (Anthropic) via Claude Code solely at the assist level, \ie, to edit or refine content produced by the authors.
Specifically, it was used to refine the language and structure of the manuscript, to edit author-written implementation code, to refine the analysis of experimental results, and to refine the presentation of research claims and conclusions.
No LLM or AI tool was used for related work and citations, figures and visual material, or dataset creation and annotation.
All experiments were designed and conducted by the authors, and all LLM suggestions were checked and verified by the authors.

\clearpage
\twocolumn[{%
  \centering
  \Large
  \textbf{\thetitle}\\
  \vspace{0.5em}Supplementary Material \\
  \vspace{1.0em}
  \normalsize
  \begin{center}
    \captionsetup{type=figure}
    \includegraphics[width=\textwidth]{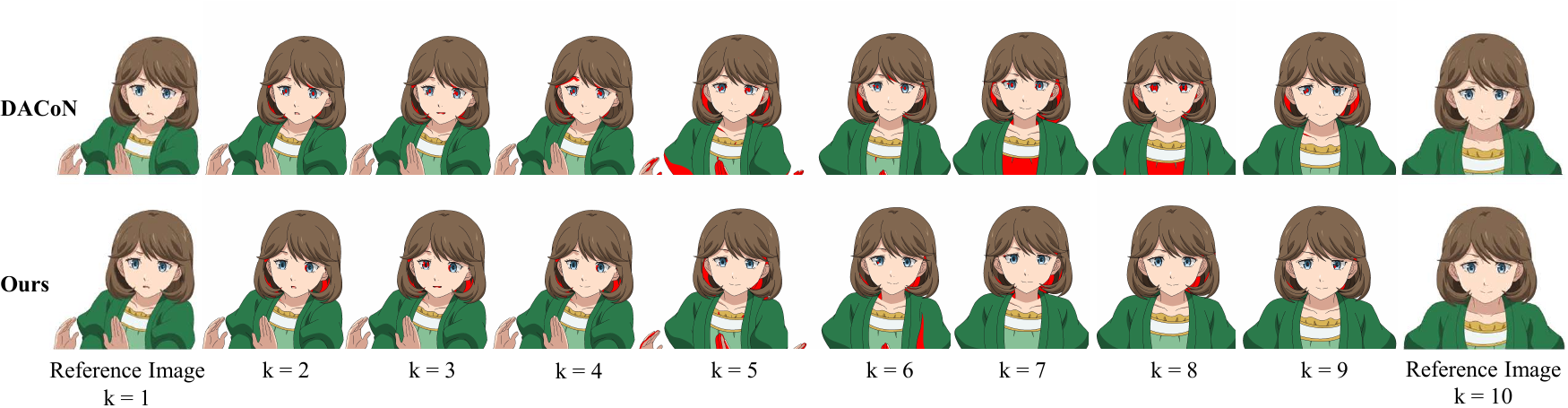}
    \captionof{figure}{Visual comparison of sequence colorization with $S=10$ on the Industrial Animation Dataset, where frames 2 to 9 are colorized with frames 1 and 10 as references. All models are trained on only 2 frames in total, \ie, the first 2 frames of a single industrial character.
    \copyright Junpei Inuzuka, IMAGICA INFOS/Restaurant to Another World 2 Project.}
    \label{fig:supp_sequence_vis}
  \end{center}
  \vspace{0.5em}
}]
\setcounter{section}{0}
\renewcommand{\thesection}{\Alph{section}}
\renewcommand{\theHsection}{appendix.\Alph{section}}
\renewcommand{\dbltopfraction}{0.95}

This supplementary material provides additional experimental results.
\Cref{sec:supp_sequence} reports sequence colorization with the first and last keyframes as references;
\cref{sec:supp_multiref} reports keyframe colorization with multiple references;
\cref{sec:supp_peca} combines our method with the test-time framework PeCA;
\cref{sec:supp_pixel_industrial} evaluates pixel-based methods on the Industrial Animation Dataset;
\cref{sec:supp_backbone_full} provides more results under identical foundation features, including more frozen foundation models;
\cref{sec:supp_adaptation} compares our method with other foundation model adaptation methods;
\cref{sec:supp_failure} analyzes the failure cases of our method;
and \cref{sec:supp_industrial_vis} shows more visual results.

\begin{table*}[t]
  \centering
  \caption{Quantitative comparison of sequence colorization with different sequence lengths $S$ on the PaintBucket-Character Dataset, where the transitional frames of each sequence are colorized with its first and last keyframes as references.}
  \label{tab:supp_sequence}
  \setlength{\tabcolsep}{3pt}
  \resizebox{\textwidth}{!}{
  \begin{tabular}{llccccccccccccccc}
    \midrule
    \multirow{2}{*}{Training Data} & \multirow{2}{*}{Method} & \multicolumn{5}{c}{$S=3$} & \multicolumn{5}{c}{$S=5$} & \multicolumn{5}{c}{$S=10$} \\
    \cmidrule(lr){3-7} \cmidrule(lr){8-12} \cmidrule(l){13-17}
    & & Acc & Acc-Thresh & Pix-Acc & Pix-F-Acc & Pix-B-MIoU & Acc & Acc-Thresh & Pix-Acc & Pix-F-Acc & Pix-B-MIoU & Acc & Acc-Thresh & Pix-Acc & Pix-F-Acc & Pix-B-MIoU \\
    \midrule
    \multirow{2}{*}{Pre-trained} & AniDoc & 29.11 & 34.23 & 91.34 & 71.04 & 97.12 & 24.34 & 28.25 & 88.84 & 60.43 & 97.95 & 21.36 & 24.51 & 85.57 & 49.86 & 98.03 \\
     & LVCD & 35.63 & 42.13 & 74.63 & 84.44 & 70.40 & 31.06 & 36.39 & 71.29 & 74.79 & 69.22 & 27.60 & 32.00 & 66.82 & 65.77 & 66.00 \\
    \midrule
    \multirow{2}{*}{1\%} & DACoN & 84.79 & 88.31 & 99.48 & 98.51 & 99.69 & 80.30 & 84.10 & 99.04 & 97.32 & 99.54 & 74.50 & 78.43 & 98.37 & 95.41 & 99.38 \\
     & Ours & \textbf{87.70} & \textbf{90.96} & \textbf{99.58} & \textbf{98.80} & \textbf{99.70} & \textbf{83.89} & \textbf{87.37} & \textbf{99.28} & \textbf{97.96} & \textbf{99.60} & \textbf{79.18} & \textbf{82.95} & \textbf{98.70} & \textbf{96.34} & \textbf{99.45} \\
    \midrule
    \multirow{2}{*}{10\%} & DACoN & 87.31 & 90.54 & 99.55 & 98.75 & 99.74 & 83.12 & 86.59 & 99.17 & 97.64 & 99.61 & 78.22 & 82.10 & 98.55 & 96.00 & 99.41 \\
     & Ours & \textbf{89.41} & \textbf{92.46} & \textbf{99.68} & \textbf{99.14} & \textbf{99.80} & \textbf{85.77} & \textbf{89.04} & \textbf{99.38} & \textbf{98.29} & \textbf{99.68} & \textbf{81.59} & \textbf{85.32} & \textbf{98.95} & \textbf{97.12} & \textbf{99.51} \\
    \midrule
    \multirow{3}{*}{100\%} & Feng \etal~\cite{5} & 89.06 & 92.44 & 99.19 & 98.39 & 99.32 & 78.13 & 82.27 & 97.58 & 93.81 & 98.44 & 68.67 & 72.63 & 95.42 & 87.09 & 97.80 \\
     & DACoN & 88.62 & 91.63 & 99.61 & 98.92 & 99.76 & 84.97 & 88.34 & 99.31 & 98.04 & 99.66 & 80.68 & 84.27 & 98.80 & 96.60 & 99.55 \\
     & Ours & \textbf{90.20} & \textbf{93.03} & \textbf{99.70} & \textbf{99.23} & \textbf{99.80} & \textbf{87.08} & \textbf{90.18} & \textbf{99.44} & \textbf{98.51} & \textbf{99.70} & \textbf{83.22} & \textbf{86.69} & \textbf{99.07} & \textbf{97.46} & \textbf{99.62} \\
    \midrule
  \end{tabular}
  }
\end{table*}

\section{Sequence Colorization}
\label{sec:supp_sequence}
\paragraph{Evaluation Protocol.}
In animation production, the transitional frames of a sequence are drawn by inbetweening from its first and last keyframes, so their segments can always be found in one of the two keyframes~\cite{5}.
Following Feng \etal~\cite{5}, we therefore colorize the transitional frames of each sequence with only its first and last keyframes as references, under three sequence lengths $S \in \{3, 5, 10\}$.
For example, with $S=10$, frames 2 to 9 can only refer to frames 1 and 10, and a larger $S$ leads to larger motion and deformation between the transitional frames and the keyframes.
On the PaintBucket-Character Dataset, as in \cref{sec:datasets}, we train models with different ratios of the training set and test them on the test set.
On the Industrial Animation Dataset, as in \cref{tab:real_data_training} (right), we train models on only 2 or 20 frames in total from a single industrial character and test them on the remaining characters.

\paragraph{Baseline Methods.}
For segment-based methods, we compare with the state-of-the-art methods DACoN~\cite{2} and Feng \etal~\cite{5}.
Since the code of Feng \etal is not publicly available, we use its reported results.
For pixel-based methods, we evaluate LVCD~\cite{15} and AniDoc~\cite{13}, which are designed for line art video colorization, with their official pre-trained weights.
As in \cref{sec:comparison}, for segment-level evaluation, we resize their outputs to the original resolution, map each pixel to its nearest color in the reference image, and fill each segment with its most frequent color.

\paragraph{Results.}
As shown in \cref{tab:supp_sequence}, all methods degrade as $S$ increases, since the transitional frames deviate further from the keyframes.
Even with post-processing, pixel-based methods fall far below all segment-based methods.
Our method outperforms DACoN on all metrics under every sequence length and data ratio, and the advantage becomes more pronounced as $S$ increases.
With the full training data, our method is comparable to Feng \etal~\cite{5} at $S=3$ but degrades much more slowly as $S$ increases, surpassing it by a large margin at $S=10$, without any design dedicated to sequence colorization.
Notably, using only 10\% of the training data, our method already surpasses all existing methods trained on the full data in segment-wise accuracy under all sequence lengths.

The same trend holds on the Industrial Animation Dataset (\cref{tab:supp_sequence_industrial}).
Trained on only 2 frames, our method outperforms DACoN by 12.34\% in Acc at $S=10$ and even surpasses DACoN trained on 20 frames under all sequence lengths.
As shown in \cref{fig:supp_sequence_vis}, the eyes consist of many small segments, and DACoN mislabels many of them in almost all transitional frames, whereas our method correctly colorizes most of them in every frame.

\begin{table}[t]
  \centering
  \caption{Sequence colorization with different sequence lengths $S$ on the Industrial Animation Dataset. Models are trained on the first 2 or all 20 frames of one industrial character. As in \cref{sec:datasets}, only segment-wise accuracy is reported on this dataset.}
  \label{tab:supp_sequence_industrial}
  \setlength{\tabcolsep}{4pt}
  \resizebox{\columnwidth}{!}{
  \begin{tabular}{clcccc}
    \midrule
    \multirow{2}{*}{Sequence Length} & \multirow{2}{*}{Method} & \multicolumn{2}{c}{2 frames} & \multicolumn{2}{c}{20 frames} \\
    \cmidrule(lr){3-4} \cmidrule(l){5-6}
    & & Acc & Acc-Thresh & Acc & Acc-Thresh \\
    \midrule
    \multirow{2}{*}{$S=3$} & DACoN & 77.48 & 84.60 & 81.67 & 87.82 \\
     & Ours & \textbf{84.83} & \textbf{89.62} & \textbf{86.97} & \textbf{91.28} \\
    \midrule
    \multirow{2}{*}{$S=5$} & DACoN & 74.13 & 81.55 & 78.80 & 85.13 \\
     & Ours & \textbf{82.93} & \textbf{87.43} & \textbf{85.05} & \textbf{89.08} \\
    \midrule
    \multirow{2}{*}{$S=10$} & DACoN & 66.07 & 74.57 & 72.17 & 79.11 \\
     & Ours & \textbf{78.41} & \textbf{82.66} & \textbf{80.26} & \textbf{84.73} \\
    \midrule
  \end{tabular}
  }
\end{table}

\section{Keyframe Colorization with Multiple References}
\label{sec:supp_multiref}
As in DACoN~\cite{2}, our method does not rely on the Multiplex Transformer, which accepts only one or two references, and thus supports any number of reference images.
Following DACoN, we use 1, 5, and all (max) images from the character color design sheet as references for keyframe colorization on the PaintBucket-Character Dataset.
\Cref{tab:supp_ref} reports the results of models trained on the full training data.
Both methods benefit from more references, and our method outperforms DACoN under all numbers of references, showing that more references do not dilute the gains of our method.

\begin{table*}[t]
  \centering
  \caption{Keyframe colorization with different numbers of reference images and with the test-time framework PeCA~\cite{36} on the PaintBucket-Character Dataset. All models are trained with the full training data. ``max-shot'' denotes using all images in the character color design sheet. Numbers in parentheses denote the gains brought by PeCA.}
  \label{tab:supp_ref}
  \label{tab:supp_peca}
  \small
  \newcommand{\gain}[1]{\,{\color{linkblue}\scriptsize(#1$\uparrow$)}}
  \begin{tabular*}{\textwidth}{@{\extracolsep{\fill}}llccccc@{}}
    \midrule
    \# of Refs & Method & Acc & Acc-Thresh & Pix-Acc & Pix-F-Acc & Pix-B-MIoU \\
    \midrule
    \multirow{4}{*}{1-shot} & DACoN & 67.87 & 72.58 & 96.99 & 91.00 & 99.08 \\
     & DACoN + PeCA & 71.12\gain{3.25} & 76.16\gain{3.58} & 97.70\gain{0.71} & 93.32\gain{2.32} & 99.42\gain{0.34} \\
    \cmidrule{2-7}
     & Ours & 70.03 & 75.02 & 97.16 & 91.95 & 99.37 \\
     & \textbf{Ours + PeCA} & \textbf{73.35}\gain{3.32} & \textbf{78.44}\gain{3.42} & \textbf{97.98}\gain{0.82} & \textbf{94.17}\gain{2.22} & \textbf{99.54}\gain{0.17} \\
    \midrule
    \multirow{4}{*}{5-shot} & DACoN & 73.25 & 77.44 & 97.74 & 93.70 & 99.13 \\
     & DACoN + PeCA & 76.69\gain{3.44} & 81.04\gain{3.60} & 98.53\gain{0.79} & 95.94\gain{2.24} & 99.42\gain{0.29} \\
    \cmidrule{2-7}
     & Ours & 75.86 & 79.86 & 98.10 & 94.58 & 99.45 \\
     & \textbf{Ours + PeCA} & \textbf{79.29}\gain{3.43} & \textbf{83.32}\gain{3.46} & \textbf{98.66}\gain{0.56} & \textbf{96.58}\gain{2.00} & \textbf{99.48}\gain{0.03} \\
    \midrule
    \multirow{4}{*}{max-shot} & DACoN & 74.47 & 78.53 & 98.06 & 94.29 & 99.23 \\
     & DACoN + PeCA & 77.73\gain{3.26} & 81.89\gain{3.36} & 98.61\gain{0.55} & 96.04\gain{1.75} & 99.55\gain{0.32} \\
    \cmidrule{2-7}
     & Ours & 77.55 & 81.29 & 98.45 & 95.39 & 99.46 \\
     & \textbf{Ours + PeCA} & \textbf{80.78}\gain{3.23} & \textbf{84.55}\gain{3.26} & \textbf{98.99}\gain{0.54} & \textbf{97.25}\gain{1.86} & \textbf{99.63}\gain{0.17} \\
    \midrule
  \end{tabular*}
\end{table*}

\section{Combining with PeCA}
\label{sec:supp_peca}
PeCA~\cite{36} is a training-free, plug-and-play test-time framework that improves segment-matching-based colorization by exploiting spatial context from the references and temporal context from the target video.
It keeps the underlying model unchanged and only operates on the segment matching results, and is thus applicable to both trained colorization models and frozen foundation models.
Our method likewise keeps the inference pipeline unchanged and only provides better segment features, so it can be directly combined with PeCA.
We use DACoN and our method as the backbones of PeCA and evaluate them under different numbers of references, with all hyperparameters set to the defaults of PeCA (top-$k=64$, $\tau=0.05$, $B=31$, and $m=4$).
As in \cref{sec:supp_multiref}, we use 1, 5, and all (max) images from the character color design sheet as references.
As shown in \cref{tab:supp_peca}, PeCA improves both methods on all metrics, and with PeCA, our method still outperforms DACoN on all metrics under all numbers of references, achieving the best results.

\section{Pixel-based Methods on the Industrial Animation Dataset}
\label{sec:supp_pixel_industrial}
\Cref{tab:cross_dataset} (left) directly tests segment-based methods trained on the PaintBucket-Character Dataset on the Industrial Animation Dataset.
We further evaluate the pixel-based methods LVCD~\cite{15} and AniDoc~\cite{13} under the same setting with their official pre-trained weights and the same post-processing as in \cref{sec:comparison}.
As shown in \cref{tab:supp_pixel_industrial}, both methods transfer poorly to industrial line art, falling far below all segment-based methods, even those trained with only 1\% of the training data.

\begin{table}[t]
  \centering
  \caption{Consecutive frame colorization on the Industrial Animation Dataset. Segment-based methods are trained with 1\% of the training data of the PaintBucket-Character Dataset, and their results are taken from \cref{tab:cross_dataset} (left). As in \cref{sec:datasets}, only segment-wise accuracy is reported on this dataset.}
  \label{tab:supp_pixel_industrial}
  \begin{tabular*}{\columnwidth}{@{\extracolsep{\fill}}llcc@{}}
    \midrule
    Method & Training Data & Acc & Acc-Thresh \\
    \midrule
    AniDoc & Pre-trained & 20.52 & 26.47 \\
    LVCD & Pre-trained & 26.41 & 35.98 \\
    \midrule
    BasicPBC & 1\% & 77.46 & 86.29 \\
    DACoN & 1\% & 74.37 & 79.00 \\
    Ours & 1\% & \textbf{83.77} & \textbf{88.42} \\
    \midrule
  \end{tabular*}
\end{table}

\section{More Results under Identical Foundation Features}
\label{sec:supp_backbone_full}
\Cref{tab:backbone} reports only Acc and Acc-Thresh for the comparison under identical foundation features.
\Cref{tab:supp_backbone_full} provides the full results under all five metrics, including DACoN + LCPM in \cref{fig:backbone_gain}.
To verify that our findings are not tied to a specific foundation model, we further replace the frozen foundation features in DACoN, DACoN + LCPM, and our method with those of other foundation models, keeping all other components and configurations unchanged (\cref{tab:supp_more_backbones}).
\begin{itemize}
  \setlength{\itemsep}{0pt}
  \setlength{\parskip}{0pt}
  \item DINOv3~\cite{45}: we use the ConvNeXt-L model of DINOv3 with an input size of $512 \times 512$ and extract features from the last stage of the encoder.
  \item SAM2~\cite{46}: we use the Large model of SAM2.1 with an input size of $1024 \times 1024$ and extract features from the last layer of the encoder.
  \item SigLIP2~\cite{47}: we use the ViT-B/16 model of SigLIP2 with an input size of $512 \times 512$ and extract features from the last layer of the encoder.
\end{itemize}
With all six foundation features, our method consistently achieves better overall results than DACoN at every data ratio on both consecutive frame and keyframe colorization, with particularly large gains on keyframe colorization under limited training data.
Adding LCPM also consistently improves DACoN, with the largest gains at 1\% of the training data, showing that LCPM effectively improves data efficiency.
These results are consistent with \cref{tab:backbone,fig:backbone_gain}: the advantage of our adapter and the data efficiency gained from LCPM are not tied to a specific foundation model.
Moreover, among all six foundation features, the fused DINOv2 and SD features achieve the best overall results for our method at every data ratio on both tasks, supporting our choice of foundation features in \cref{sec:method}.

\begin{table*}[t]
  \centering
  \caption{Comparison of different foundation model adaptation methods on consecutive frame and keyframe colorization on the PaintBucket-Character Dataset, all with DINOv2 features only. Params and Train Mem. denote the number of trainable parameters and the peak training memory.}
  \label{tab:supp_adaptation}
  \setlength{\tabcolsep}{3pt}
  \resizebox{\textwidth}{!}{
  \begin{tabular}{llcccccccccccc}
    \midrule
    \multirow{2}{*}{Data Ratio} & \multirow{2}{*}{Method} & \multicolumn{5}{c}{Consecutive Frame} & \multicolumn{5}{c}{Keyframe} & \multirow{2}{*}{\shortstack{Params\\(M)}} & \multirow{2}{*}{\shortstack{Train Mem.\\(GB)}} \\
    \cmidrule(lr){3-7} \cmidrule(lr){8-12}
    & & Acc & Acc-Thresh & Pix-Acc & Pix-F-Acc & Pix-B-MIoU & Acc & Acc-Thresh & Pix-Acc & Pix-F-Acc & Pix-B-MIoU & & \\
    \midrule
    \multirow{4}{*}{1\%} & Probe & 73.56 & 77.37 & 98.91 & 96.65 & 99.53 & 56.23 & 60.32 & 95.71 & 87.08 & 98.62 & 0.33 & 4.66 \\
     & Full & 74.15 & 78.05 & 98.85 & 96.51 & 99.49 & 54.41 & 58.33 & 93.67 & 81.81 & 97.49 & 304.70 & 16.23 \\
     & LoRA & 74.52 & 78.41 & 99.06 & 97.12 & \textbf{99.59} & 57.53 & 61.93 & 96.40 & 89.14 & \textbf{98.82} & 2.69 & 10.46 \\
     & Ours & \textbf{83.17} & \textbf{86.61} & \textbf{99.17} & \textbf{97.67} & 99.55 & \textbf{64.85} & \textbf{69.25} & \textbf{96.44} & \textbf{89.83} & 98.37 & 0.52 & 5.36 \\
    \cmidrule(r){1-2} \cmidrule(lr){3-7} \cmidrule(lr){8-12} \cmidrule(l){13-14}
    \multirow{4}{*}{10\%} & Probe & 74.78 & 78.55 & 98.99 & 96.88 & 99.59 & 58.34 & 62.46 & 96.22 & 88.67 & 99.03 & 0.33 & 5.23 \\
     & Full & 77.62 & 81.68 & 99.04 & 97.20 & 99.48 & 60.07 & 64.51 & 96.23 & 88.72 & 98.98 & 304.70 & 16.98 \\
     & LoRA & 78.30 & 82.49 & 99.18 & 97.49 & 99.60 & 62.77 & 67.53 & \textbf{97.07} & 90.91 & \textbf{99.37} & 2.69 & 11.21 \\
     & Ours & \textbf{84.55} & \textbf{87.76} & \textbf{99.25} & \textbf{97.92} & \textbf{99.61} & \textbf{67.22} & \textbf{71.68} & 97.00 & \textbf{91.30} & 99.15 & 0.52 & 6.22 \\
    \cmidrule(r){1-2} \cmidrule(lr){3-7} \cmidrule(lr){8-12} \cmidrule(l){13-14}
    \multirow{4}{*}{100\%} & Probe & 76.68 & 80.60 & 99.12 & 97.32 & 99.62 & 61.04 & 65.59 & 96.55 & 89.77 & 99.18 & 0.33 & 5.47 \\
     & Full & 80.99 & 85.05 & 99.22 & 97.60 & 99.64 & 63.47 & 68.30 & 96.75 & 89.95 & 99.22 & 304.70 & 17.29 \\
     & LoRA & 81.70 & 85.71 & 99.29 & 97.89 & 99.66 & 66.33 & 71.22 & \textbf{97.29} & 91.47 & \textbf{99.35} & 2.69 & 11.52 \\
     & Ours & \textbf{85.43} & \textbf{88.66} & \textbf{99.34} & \textbf{98.18} & \textbf{99.67} & \textbf{68.98} & \textbf{73.76} & 97.26 & \textbf{91.75} & 99.30 & 0.52 & 6.45 \\
    \midrule
  \end{tabular}
  }
\end{table*}

\section{Comparison with Other Foundation Model Adaptation Methods}
\label{sec:supp_adaptation}
Our method keeps the foundation model frozen and trains only a lightweight adapter to supply the priors it lacks.
Following the taxonomy of VPT~\cite{48}, common alternatives include freezing the foundation model and training only a head, fully fine-tuning the foundation model, and parameter-efficient fine-tuning methods that add a small number of trainable parameters to the foundation model, such as LoRA~\cite{49}.
The latter two allow the foundation model to implicitly learn the required priors from the training data, including the color-guide lines in the input line art.
We compare our method with the following commonly used adaptation methods, all with DINOv2 features only, where DINOv2 is frozen in all methods except Full:
\begin{itemize}
  \setlength{\itemsep}{0pt}
  \setlength{\parskip}{0pt}
  \item Probe: utilize a two-layer MLP, instead of our adapter, as the head.
  \item Full: fully update all DINOv2 and head parameters, with a learning rate of $10^{-5}$ for DINOv2.
  \item LoRA: insert LoRA modules ($r=16$, $\alpha=32$) into the qkv and output projections of the attention layers in all Transformer blocks, and train them together with the head, with a learning rate of $10^{-4}$ for LoRA.
  \item Ours: train only our adapter.
\end{itemize}
Apart from these changes, all other components and training configurations of the four models are the same as in \cref{sec:implementation}.
We train the models with 1\%, 10\%, and 100\% of the training data, evaluate them on consecutive frame and keyframe colorization on the PaintBucket-Character Dataset, and report the number of trainable parameters and the peak training memory.

As shown in \cref{tab:supp_adaptation}, our method achieves better overall results than all the other adaptation methods at every data ratio on both tasks, while using significantly fewer trainable parameters and less peak training memory than Full and LoRA.
The margins are largest at 1\% of the training data, where our method improves Acc over the best alternative, LoRA, by 8.65\% on consecutive frame colorization and 7.32\% on keyframe colorization.

Among the alternatives, methods that use fewer trainable parameters, \ie, Probe and LoRA, outperform Full in keyframe Acc at 1\% of the training data, consistent with the observation of VPT~\cite{48} in the low-data regime.
This trend, however, is reversed for Probe when more training data is available, whereas LoRA consistently outperforms Full across data ratios.

Notably, using only 10\% of the training data, our method already performs on par with or better than all the other three methods trained on the full data on both tasks.
This shows that, compared with learning them implicitly, explicitly encoding the color-guide lines as an inductive bias in our adapter effectively improves data efficiency.

\section{Failure Case Analysis}
\label{sec:supp_failure}
\begin{figure}[t]
  \centering
  \includegraphics[width=\columnwidth]{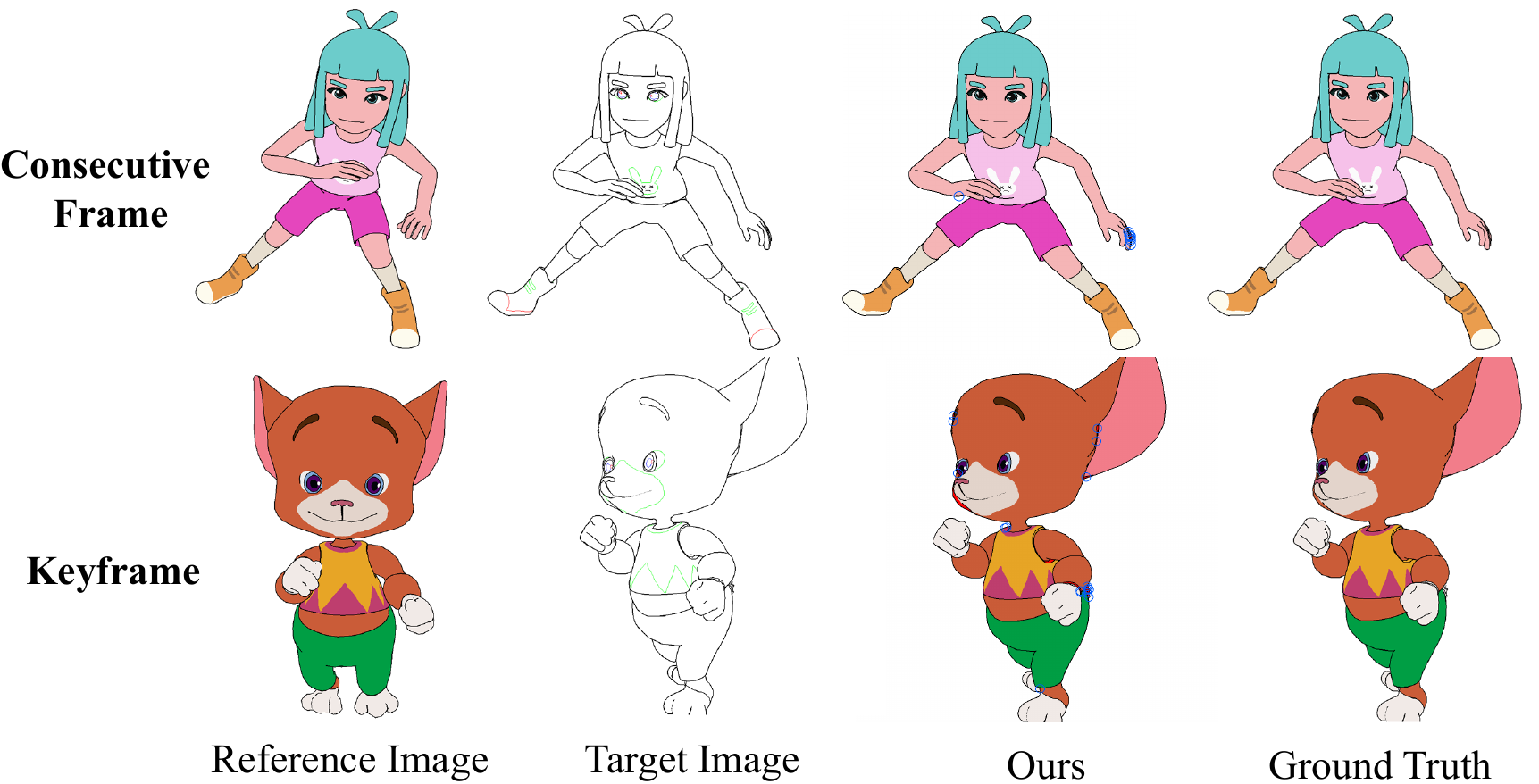}
  \caption{Typical failure cases of our method on consecutive frame (top) and keyframe (bottom) colorization on the PaintBucket-Character Dataset. The model is trained with the full training data. Mislabeled tiny segments are circled in blue.}
  \label{fig:supp_failure_tiny}
\end{figure}
To analyze the main failure cases of our method, we examine every segment of the test set of the PaintBucket-Character Dataset colorized by our model trained with the full training data on both tasks:
\begin{itemize}
  \setlength{\itemsep}{0pt}
  \setlength{\parskip}{0pt}
  \item Keyframe colorization (3,000 frames, 204,772 segments): each frame uses a single image from the character color design sheet as the reference.
  \item Consecutive frame colorization (2,850 frames, 194,542 segments): each frame uses the ground truth of its previous frame as the reference, excluding the first frame of each 20-frame clip.
\end{itemize}
Similar to the size-based grouping of COCO~\cite{50}, we divide segments into four groups by their area relative to the whole image, \ie, tiny, small, medium, and large, with thresholds of 0.005\%, 0.1\%, and 1\%.

As shown in \cref{tab:supp_failure}, the errors of our method concentrate on tiny segments on both tasks.
On average, tiny segments account for about 33.6\% of the segments in a frame but only 0.03\% of its pixels on both tasks, yet they contribute 52.73\% and 60.71\% of all errors on keyframe and consecutive frame colorization, respectively.
Together with small segments, they account for 84.87\% and 90.35\% of all errors.
In contrast, large segments, which cover 94.60\% of the pixels, account for only 3.04\% and 1.42\% of all errors.
This also explains why the pixel-wise metrics are much higher than the segment-wise accuracy in \cref{tab:quantitative_comparison_dual}.

\Cref{fig:supp_failure_tiny} shows typical failure cases, where most mislabeled segments are tiny segments, such as those around the eyes and hands.
Such tiny segments have almost no distinct features after downsampling in the foundation models, and their representations are dominated by the surrounding lines and adjacent segments, so they are often filled with the colors of adjacent segments.
Many of them are thin gaps produced during line drawing rather than semantic parts, which have little effect on visual quality but substantially lower the segment-wise accuracy.
Since every segment must be correctly colorized in production, handling tiny segments, \eg, by preserving high-resolution features, is a promising direction for future work.

\begin{table}[!htb]
  \centering
  \caption{Proportions (\%) of segments, pixels, and errors of our method in each size group, averaged over frames.}
  \label{tab:supp_failure}
  \setlength{\tabcolsep}{3pt}
  \resizebox{\columnwidth}{!}{%
  \begin{tabular}{@{}lcccccc@{}}
    \midrule
    \multirow{2}{*}{Size} & \multicolumn{3}{c}{Keyframe} & \multicolumn{3}{c}{Consecutive Frame} \\
    \cmidrule(lr){2-4} \cmidrule(l){5-7}
    & Segments & Pixels & Errors & Segments & Pixels & Errors \\
    \midrule
    Tiny & 33.63 & 0.03 & 52.73 & 33.64 & 0.03 & 60.71 \\
    Small & 31.82 & 0.72 & 32.14 & 31.78 & 0.72 & 29.64 \\
    Medium & 20.89 & 4.65 & 12.09 & 20.90 & 4.65 & 8.24 \\
    Large & 13.66 & 94.60 & 3.04 & 13.68 & 94.60 & 1.42 \\
    \midrule
  \end{tabular}%
  }
\end{table}

\begin{table*}[p]
  \centering
  \caption{Full results of consecutive frame and keyframe colorization on the PaintBucket-Character Dataset with different frozen foundation features, complementing \cref{tab:backbone,fig:backbone_gain}. ``Fused'' denotes fusing DINOv2 and SD features by the same gated fusion for DACoN, DACoN + LCPM, and Ours. DACoN + LCPM denotes adding LCPM to DACoN as in \cref{fig:backbone_gain}.}
  \label{tab:supp_backbone_full}
  \label{tab:supp_more_backbones}
  \renewcommand{\arraystretch}{0.95}
  \setlength{\tabcolsep}{3pt}
  \resizebox{\textwidth}{!}{
  \begin{tabular}{lllcccccccccc}
    \midrule
    \multirow{2}{*}{Features} & \multirow{2}{*}{Data Ratio} & \multirow{2}{*}{Method} &
    \multicolumn{5}{c}{Consecutive Frame} &
    \multicolumn{5}{c}{Keyframe} \\
    \cmidrule(lr){4-8} \cmidrule(l){9-13}
    & & & Acc & Acc-Thresh & Pix-Acc & Pix-F-Acc & Pix-B-MIoU
      & Acc & Acc-Thresh & Pix-Acc & Pix-F-Acc & Pix-B-MIoU \\
    \midrule
    \multirow{9}{*}{DINOv2} & \multirow{3}{*}{1\%} & DACoN & 80.35 & 84.26 & 99.04 & 97.25 & \textbf{99.56} & 56.91 & 61.27 & 93.97 & 83.35 & 98.07 \\
      &  & DACoN + LCPM & 83.16 & 86.52 & 99.13 & 97.64 & 99.49 & 64.51 & 68.80 & 95.22 & 86.52 & 98.06 \\
      &  & Ours & \textbf{83.17} & \textbf{86.61} & \textbf{99.17} & \textbf{97.67} & 99.55 & \textbf{64.85} & \textbf{69.25} & \textbf{96.44} & \textbf{89.83} & \textbf{98.37} \\
    \cmidrule(lr){2-3} \cmidrule(lr){4-8} \cmidrule(l){9-13}
      & \multirow{3}{*}{10\%} & DACoN & 83.01 & 86.73 & 99.17 & 97.69 & 99.61 & 63.05 & 67.58 & 95.43 & 87.07 & 98.85 \\
      &  & DACoN + LCPM & \textbf{84.57} & \textbf{87.78} & \textbf{99.27} & \textbf{97.96} & \textbf{99.65} & 66.38 & 70.79 & 96.36 & 89.71 & 98.71 \\
      &  & Ours & 84.55 & 87.76 & 99.25 & 97.92 & 99.61 & \textbf{67.22} & \textbf{71.68} & \textbf{97.00} & \textbf{91.30} & \textbf{99.15} \\
    \cmidrule(lr){2-3} \cmidrule(lr){4-8} \cmidrule(l){9-13}
      & \multirow{3}{*}{100\%} & DACoN & 84.76 & 88.23 & 99.27 & 97.97 & 99.63 & 67.87 & 72.58 & 96.99 & 91.00 & 99.08 \\
      &  & DACoN + LCPM & 85.37 & \textbf{88.66} & \textbf{99.34} & \textbf{98.18} & 99.64 & 68.04 & 73.25 & 97.24 & 91.64 & 99.21 \\
      &  & Ours & \textbf{85.43} & \textbf{88.66} & \textbf{99.34} & \textbf{98.18} & \textbf{99.67} & \textbf{68.98} & \textbf{73.76} & \textbf{97.26} & \textbf{91.75} & \textbf{99.30} \\
    \midrule
    \multirow{9}{*}{SD} & \multirow{3}{*}{1\%} & DACoN & 78.63 & 82.84 & 98.60 & 96.05 & 99.30 & 43.18 & 46.49 & 86.31 & 57.57 & \textbf{96.62} \\
      &  & DACoN + LCPM & 80.31 & 84.11 & 98.76 & 96.37 & 99.35 & 47.99 & 51.28 & 87.48 & 60.83 & 96.10 \\
      &  & Ours & \textbf{81.20} & \textbf{85.23} & \textbf{98.95} & \textbf{96.98} & \textbf{99.47} & \textbf{51.28} & \textbf{55.34} & \textbf{88.79} & \textbf{65.31} & 96.20 \\
    \cmidrule(lr){2-3} \cmidrule(lr){4-8} \cmidrule(l){9-13}
      & \multirow{3}{*}{10\%} & DACoN & 82.67 & 86.57 & 99.08 & 97.43 & 99.58 & 56.24 & 60.57 & 90.79 & 73.78 & 97.47 \\
      &  & DACoN + LCPM & 83.75 & 87.31 & 99.15 & 97.57 & \textbf{99.59} & 59.52 & 63.76 & 91.83 & 75.91 & 97.73 \\
      &  & Ours & \textbf{84.12} & \textbf{87.78} & \textbf{99.21} & \textbf{97.81} & 99.57 & \textbf{60.25} & \textbf{64.62} & \textbf{92.49} & \textbf{78.25} & \textbf{98.12} \\
    \cmidrule(lr){2-3} \cmidrule(lr){4-8} \cmidrule(l){9-13}
      & \multirow{3}{*}{100\%} & DACoN & 84.87 & 88.62 & 99.28 & 98.01 & 99.62 & 62.50 & 67.15 & 93.14 & 80.97 & 98.52 \\
      &  & DACoN + LCPM & \textbf{85.46} & \textbf{89.05} & 99.32 & 98.10 & \textbf{99.63} & 63.90 & 68.57 & 93.72 & 82.47 & 98.24 \\
      &  & Ours & 85.43 & 89.04 & \textbf{99.34} & \textbf{98.20} & 99.62 & \textbf{64.94} & \textbf{69.63} & \textbf{94.78} & \textbf{85.28} & \textbf{98.59} \\
    \midrule
    \multirow{9}{*}{Fused} & \multirow{3}{*}{1\%} & DACoN & 81.35 & 85.36 & 99.10 & 97.49 & 99.60 & 58.32 & 62.95 & 95.06 & 86.02 & 98.23 \\
      &  & DACoN + LCPM & 83.44 & 87.08 & 99.20 & 97.79 & 99.54 & 63.58 & 68.21 & 95.14 & 86.67 & 97.65 \\
      &  & Ours & \textbf{83.46} & \textbf{87.12} & \textbf{99.29} & \textbf{97.94} & \textbf{99.65} & \textbf{65.25} & \textbf{70.03} & \textbf{96.41} & \textbf{89.83} & \textbf{98.32} \\
    \cmidrule(lr){2-3} \cmidrule(lr){4-8} \cmidrule(l){9-13}
      & \multirow{3}{*}{10\%} & DACoN & 83.94 & 87.78 & 99.23 & 97.87 & 99.63 & 65.09 & 69.77 & 96.49 & 89.79 & \textbf{99.06} \\
      &  & DACoN + LCPM & 84.91 & 88.36 & 99.29 & 98.01 & \textbf{99.66} & 67.41 & 71.92 & 96.68 & 90.24 & 98.97 \\
      &  & Ours & \textbf{85.30} & \textbf{88.84} & \textbf{99.34} & \textbf{98.17} & 99.64 & \textbf{68.28} & \textbf{72.80} & \textbf{96.80} & \textbf{90.74} & 98.73 \\
    \cmidrule(lr){2-3} \cmidrule(lr){4-8} \cmidrule(l){9-13}
      & \multirow{3}{*}{100\%} & DACoN & 85.83 & 89.45 & 99.34 & 98.17 & 99.68 & 69.34 & 74.43 & 96.95 & 91.11 & 99.25 \\
      &  & DACoN + LCPM & 86.08 & 89.53 & 99.37 & 98.29 & 99.68 & 69.63 & 74.49 & 97.15 & 91.54 & 99.33 \\
      &  & Ours & \textbf{86.44} & \textbf{89.78} & \textbf{99.41} & \textbf{98.40} & \textbf{99.71} & \textbf{70.03} & \textbf{75.02} & \textbf{97.16} & \textbf{91.95} & \textbf{99.37} \\
    \midrule
    \multirow{9}{*}{DINOv3} & \multirow{3}{*}{1\%} & DACoN & 75.33 & 79.44 & 97.70 & 93.74 & 98.76 & 40.26 & 43.35 & 86.51 & 60.23 & 95.64 \\
     &  & DACoN + LCPM & 79.36 & 82.99 & 98.20 & 95.32 & 98.82 & 49.93 & 53.15 & 87.60 & 65.11 & \textbf{96.54} \\
     &  & Ours & \textbf{79.43} & \textbf{83.15} & \textbf{98.58} & \textbf{95.86} & \textbf{99.17} & \textbf{54.47} & \textbf{58.00} & \textbf{90.90} & \textbf{73.60} & 96.11 \\
    \cmidrule(lr){2-3} \cmidrule(lr){4-8} \cmidrule(l){9-13}
     & \multirow{3}{*}{10\%} & DACoN & 80.25 & 83.86 & 98.52 & 95.95 & 99.28 & 56.83 & 60.74 & 93.62 & 81.44 & 98.22 \\
     &  & DACoN + LCPM & 81.84 & 85.09 & 98.60 & 96.47 & 99.22 & 59.40 & 63.13 & 93.43 & 82.47 & 97.71 \\
     &  & Ours & \textbf{82.30} & \textbf{85.64} & \textbf{98.90} & \textbf{96.82} & \textbf{99.45} & \textbf{60.61} & \textbf{64.09} & \textbf{95.01} & \textbf{84.11} & \textbf{98.44} \\
    \cmidrule(lr){2-3} \cmidrule(lr){4-8} \cmidrule(l){9-13}
     & \multirow{3}{*}{100\%} & DACoN & 82.19 & 85.70 & 98.68 & 96.60 & 99.30 & 60.65 & 64.78 & 93.53 & 85.07 & 96.44 \\
     &  & DACoN + LCPM & 83.22 & 86.46 & 98.91 & 96.90 & 99.50 & 64.63 & 68.93 & 95.83 & 87.57 & \textbf{98.76} \\
     &  & Ours & \textbf{83.31} & \textbf{86.74} & \textbf{99.03} & \textbf{97.24} & \textbf{99.58} & \textbf{64.76} & \textbf{69.08} & \textbf{95.91} & \textbf{88.00} & 98.62 \\
    \midrule
    \multirow{9}{*}{SAM2} & \multirow{3}{*}{1\%} & DACoN & 76.95 & 81.32 & 98.25 & 94.98 & 99.09 & 37.25 & 40.38 & 84.40 & 52.29 & 94.44 \\
      &  & DACoN + LCPM & 78.74 & 82.77 & 98.41 & 95.50 & 99.08 & 42.44 & 45.42 & 85.33 & 54.69 & 94.57 \\
      &  & Ours & \textbf{80.10} & \textbf{84.01} & \textbf{98.62} & \textbf{96.25} & \textbf{99.20} & \textbf{45.21} & \textbf{48.50} & \textbf{86.61} & \textbf{59.44} & \textbf{95.18} \\
    \cmidrule(lr){2-3} \cmidrule(lr){4-8} \cmidrule(l){9-13}
      & \multirow{3}{*}{10\%} & DACoN & 80.65 & 84.46 & 98.68 & 96.38 & \textbf{99.29} & 46.15 & 49.44 & 86.00 & 58.63 & \textbf{96.23} \\
      &  & DACoN + LCPM & 82.01 & 85.43 & 98.75 & 96.65 & \textbf{99.29} & \textbf{49.93} & 53.25 & 87.98 & 63.72 & 96.03 \\
      &  & Ours & \textbf{82.34} & \textbf{85.77} & \textbf{98.77} & \textbf{96.77} & 99.27 & 49.90 & \textbf{53.40} & \textbf{88.50} & \textbf{65.38} & 96.00 \\
    \cmidrule(lr){2-3} \cmidrule(lr){4-8} \cmidrule(l){9-13}
      & \multirow{3}{*}{100\%} & DACoN & 82.30 & 85.79 & 98.81 & 96.79 & 99.38 & 50.93 & 54.07 & 87.33 & 63.18 & \textbf{97.39} \\
      &  & DACoN + LCPM & 82.96 & 86.35 & 98.84 & 96.82 & 99.32 & 53.81 & 57.37 & 88.79 & 66.77 & 97.11 \\
      &  & Ours & \textbf{83.44} & \textbf{86.66} & \textbf{98.87} & \textbf{97.02} & \textbf{99.43} & \textbf{54.54} & \textbf{58.06} & \textbf{89.71} & \textbf{68.55} & 97.24 \\
    \midrule
    \multirow{9}{*}{SigLIP2} & \multirow{3}{*}{1\%} & DACoN & 74.75 & 78.78 & 97.97 & 94.61 & 98.63 & 48.08 & 52.07 & 89.21 & 70.76 & 92.41 \\
      &  & DACoN + LCPM & \textbf{78.23} & \textbf{81.56} & 98.16 & 95.13 & 98.73 & 55.07 & 58.47 & 89.28 & 69.93 & 94.70 \\
      &  & Ours & 76.47 & 79.93 & \textbf{98.31} & \textbf{95.31} & \textbf{98.93} & \textbf{56.70} & \textbf{60.73} & \textbf{92.72} & \textbf{79.38} & \textbf{95.35} \\
    \cmidrule(lr){2-3} \cmidrule(lr){4-8} \cmidrule(l){9-13}
      & \multirow{3}{*}{10\%} & DACoN & 79.43 & 83.01 & 98.48 & 95.99 & 98.99 & 56.69 & 60.39 & 92.17 & 78.50 & 96.00 \\
      &  & DACoN + LCPM & 80.79 & 83.96 & 98.56 & 96.28 & 99.01 & \textbf{59.77} & \textbf{63.46} & 93.02 & 81.17 & 96.21 \\
      &  & Ours & \textbf{81.23} & \textbf{84.39} & \textbf{98.70} & \textbf{96.58} & \textbf{99.11} & 59.66 & 63.35 & \textbf{93.75} & \textbf{82.53} & \textbf{96.60} \\
    \cmidrule(lr){2-3} \cmidrule(lr){4-8} \cmidrule(l){9-13}
      & \multirow{3}{*}{100\%} & DACoN & 81.85 & 85.23 & 98.65 & 96.43 & 99.10 & 61.32 & 65.27 & 94.44 & 84.36 & \textbf{98.03} \\
      &  & DACoN + LCPM & 82.41 & 85.66 & 98.68 & 96.58 & 99.11 & 61.97 & 65.79 & 94.09 & 83.74 & 97.62 \\
      &  & Ours & \textbf{82.90} & \textbf{86.24} & \textbf{98.90} & \textbf{97.23} & \textbf{99.17} & \textbf{62.95} & \textbf{66.71} & \textbf{94.59} & \textbf{85.06} & 97.49 \\
    \midrule
  \end{tabular}
  }
\end{table*}

\section{More Visual Results}
\label{sec:supp_industrial_vis}
\begin{figure*}[p]
  \centering
  \includegraphics[width=\textwidth]{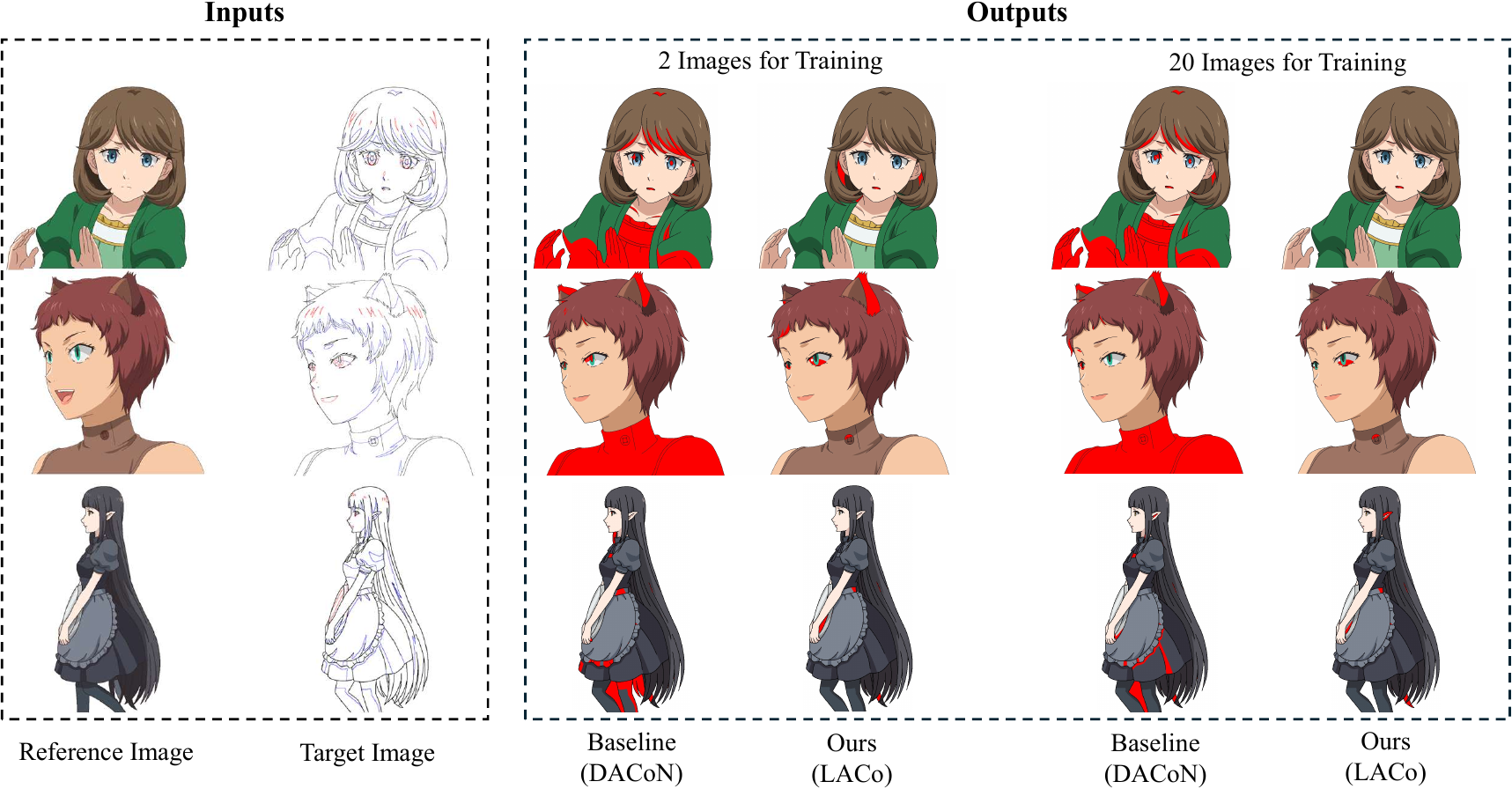}
  \caption{Visual comparison of models trained on the first 2 (left) or all 20 (right) frames of one industrial character and tested on the Industrial Animation Dataset.
  \copyright Junpei Inuzuka, IMAGICA INFOS/Restaurant to Another World 2 Project.}
  \label{fig:supp_industrial}
  \vspace{1em}
  \includegraphics[width=\textwidth]{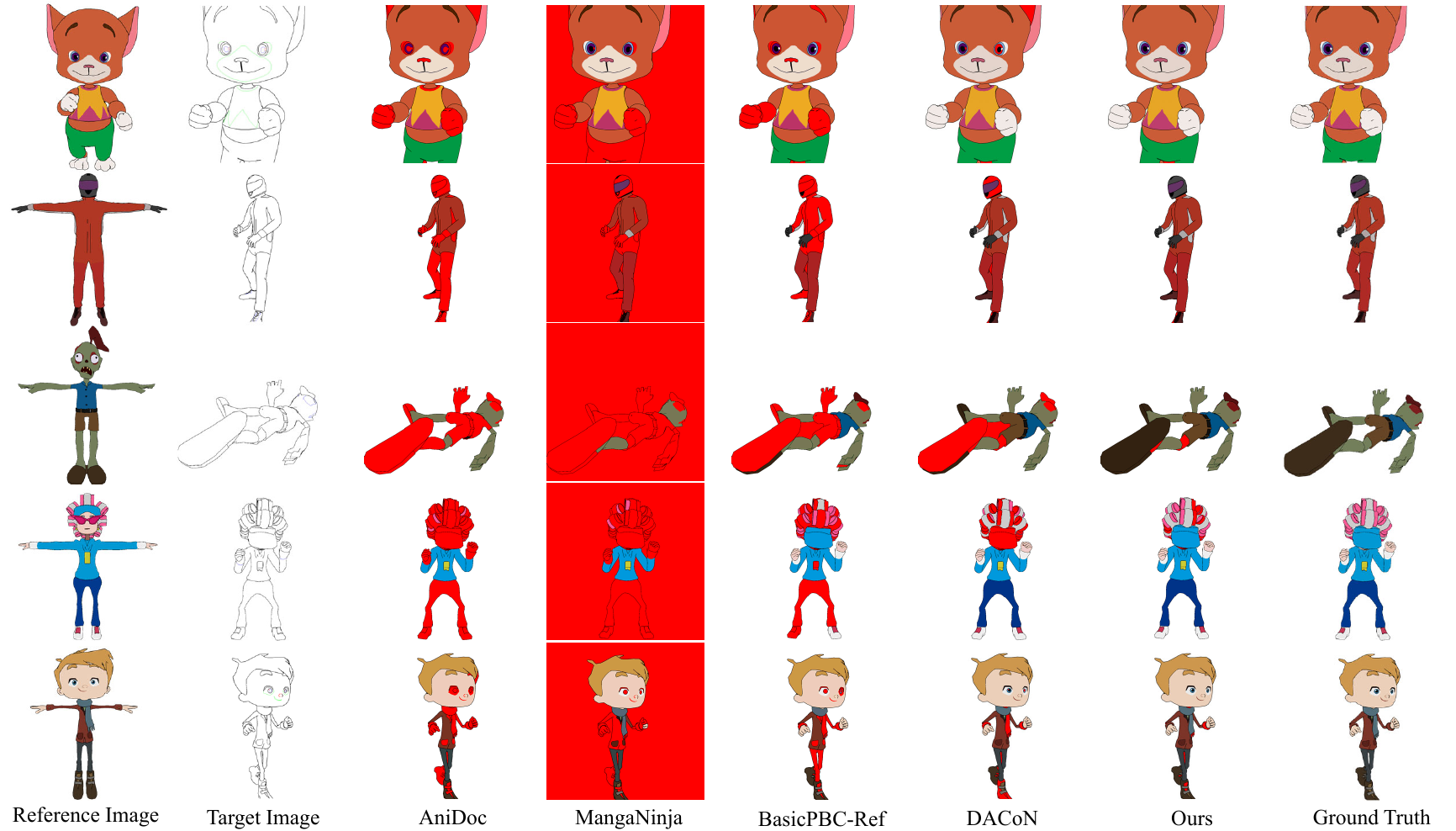}
  \caption{Visual comparison of keyframe colorization on the PaintBucket-Character Dataset. All models are trained on this dataset with 1\% of the training data.}
  \label{fig:supp_keyframe_vis}
\end{figure*}

\Cref{tab:real_data_training} (right) trains models directly on the first 2 or all 20 frames of one industrial character and tests them on the remaining characters of the Industrial Animation Dataset.
\Cref{fig:supp_industrial} shows the corresponding qualitative results, where our method produces fewer mislabeled segments than DACoN with either 2 or 20 training frames, consistent with the quantitative results.

\Cref{fig:supp_keyframe_vis} shows more qualitative results of keyframe colorization on the PaintBucket-Character Dataset, where our method also produces fewer mislabeled segments than both pixel-based and segment-based methods.

\clearpage

\clearpage


{
    \small
    \begin{thebibliography}{42}
\providecommand{\natexlab}[1]{#1}
\providecommand{\url}[1]{\texttt{#1}}
\expandafter\ifx\csname urlstyle\endcsname\relax
  \providecommand{\doi}[1]{doi: #1}\else
  \providecommand{\doi}{doi: \begingroup \urlstyle{rm}\Url}\fi

\bibitem[Baranchuk et~al.(2022)Baranchuk, Voynov, Rubachev, Khrulkov, and
  Babenko]{39}
Dmitry Baranchuk, Andrey Voynov, Ivan Rubachev, Valentin Khrulkov, and Artem
  Babenko.
\newblock Label-efficient semantic segmentation with diffusion models.
\newblock In \emph{International Conference on Learning Representations}, 2022.

\bibitem[Casey et~al.(2021)Casey, P{\'e}rez, and Li]{1}
Evan Casey, V{\'\i}ctor P{\'e}rez, and Zhuoru Li.
\newblock The animation transformer: Visual correspondence via segment
  matching.
\newblock In \emph{2021 IEEE/CVF International Conference on Computer Vision
  (ICCV)}, pages 11303--11312, 2021.

\bibitem[Chen et~al.(2022)Chen, Zhang, Gao, He, Xia, Shi, and Zhang]{19}
Shu-Yu Chen, Jia-Qi Zhang, Lin Gao, Yue He, Shihong Xia, Min Shi, and Fang-Lue
  Zhang.
\newblock Active colorization for cartoon line drawings.
\newblock \emph{IEEE Transactions on Visualization and Computer Graphics},
  28\penalty0 (2):\penalty0 1198--1208, 2022.

\bibitem[Dai et~al.(2024{\natexlab{a}})Dai, Li, Zhou, Luo, Li, and Loy]{3}
Yuekun Dai, Qinyue Li, Shangchen Zhou, Yihang Luo, Chongyi Li, and Chen~Change
  Loy.
\newblock Paint bucket colorization using anime character color design sheets.
\newblock \emph{arXiv preprint arXiv:2410.19424}, 2024{\natexlab{a}}.

\bibitem[Dai et~al.(2024{\natexlab{b}})Dai, Zhou, Li, Li, and Loy]{4}
Yuekun Dai, Shangchen Zhou, Qinyue Li, Chongyi Li, and Chen~Change Loy.
\newblock Learning inclusion matching for animation paint bucket colorization.
\newblock In \emph{2024 IEEE/CVF Conference on Computer Vision and Pattern
  Recognition (CVPR)}, pages 25544--25553. IEEE, 2024{\natexlab{b}}.

\bibitem[Feng et~al.(2025)Feng, Huang, Wang, Huang, Haihang, Zou, Li, and
  Zou]{5}
Xiaoyi Feng, Tao Huang, Peng Wang, Zizhou Huang, Zhang Haihang, Yuntao Zou,
  Dagang Li, and Kaifeng Zou.
\newblock A unified framework for industrial cel-animation colorization with
  temporal-structural awareness.
\newblock In \emph{Proceedings of the IEEE/CVF International Conference on
  Computer Vision (ICCV)}, pages 19301--19310, 2025.

\bibitem[Fu et~al.(2024)Fu, Hamilton, Brandt, Feldmann, Zhang, and Freeman]{42}
Stephanie Fu, Mark Hamilton, Laura~E Brandt, Axel Feldmann, Zhoutong Zhang, and
  William Freeman.
\newblock Featup: A model-agnostic framework for features at any resolution.
\newblock In \emph{International Conference on Learning Representations}, pages
  45324--45350, 2024.

\bibitem[Hou et~al.(2021)Hou, Zhou, and Feng]{38}
Qibin Hou, Daquan Zhou, and Jiashi Feng.
\newblock Coordinate attention for efficient mobile network design.
\newblock In \emph{2021 IEEE/CVF conference on computer vision and pattern
  recognition (CVPR)}, pages 13708--13717. IEEE, 2021.

\bibitem[Hu et~al.(2022)Hu, yelong shen, Wallis, Allen-Zhu, Li, Wang, Wang, and
  Chen]{49}
Edward~J Hu, yelong shen, Phillip Wallis, Zeyuan Allen-Zhu, Yuanzhi Li, Shean
  Wang, Lu Wang, and Weizhu Chen.
\newblock Lo{RA}: Low-rank adaptation of large language models.
\newblock In \emph{International Conference on Learning Representations}, 2022.

\bibitem[Huang et~al.(2026)Huang, Mo, and Gao]{29}
Bin Huang, Haoran Mo, and Chengying Gao.
\newblock Topocolor: Topology-aware region correspondence for line art
  colorization.
\newblock \emph{IEEE Transactions on Visualization and Computer Graphics},
  2026.

\bibitem[Huang et~al.(2024)Huang, Zhang, and Liao]{15}
Zhitong Huang, Mohan Zhang, and Jing Liao.
\newblock Lvcd: reference-based lineart video colorization with diffusion
  models.
\newblock \emph{ACM Transactions on Graphics (TOG)}, 43\penalty0 (6):\penalty0
  1--11, 2024.

\bibitem[Jia et~al.(2022)Jia, Tang, Chen, Cardie, Belongie, Hariharan, and
  Lim]{48}
Menglin Jia, Luming Tang, Bor-Chun Chen, Claire Cardie, Serge Belongie, Bharath
  Hariharan, and Ser-Nam Lim.
\newblock Visual prompt tuning.
\newblock In \emph{European Conference on Computer Vision (ECCV)}, 2022.

\bibitem[Kim et~al.(2019)Kim, Jhoo, Park, and Yoo]{30}
Hyunsu Kim, Ho~Young Jhoo, Eunhyeok Park, and Sungjoo Yoo.
\newblock Tag2pix: Line art colorization using text tag with secat and changing
  loss.
\newblock In \emph{2019 IEEE/CVF International Conference on Computer Vision
  (ICCV)}, pages 9055--9064. IEEE, 2019.

\bibitem[Lin and Jiao(2026)]{36}
Dongheng Lin and Jianbo Jiao.
\newblock Peca: Palette context assisted inference for test-time paint-bucket
  colourisation on animation videos.
\newblock In \emph{European Conference on Computer Vision}, pages 392--410.
  Springer, 2026.

\bibitem[Lin et~al.(2014)Lin, Maire, Belongie, Hays, Perona, Ramanan,
  Doll{\'a}r, and Zitnick]{50}
Tsung-Yi Lin, Michael Maire, Serge Belongie, James Hays, Pietro Perona, Deva
  Ramanan, Piotr Doll{\'a}r, and C.~Lawrence Zitnick.
\newblock Microsoft coco: Common objects in context.
\newblock In \emph{European conference on computer vision(ECCV)}, pages
  740--755. Springer, 2014.

\bibitem[Liu et~al.(2025)Liu, Cheng, Chen, Xiao, Ouyang, Zhu, Liu, Shen, Chen,
  and Luo]{16}
Zhiheng Liu, Ka~Leong Cheng, Xi Chen, Jie Xiao, Hao Ouyang, Kai Zhu, Yu Liu,
  Yujun Shen, Qifeng Chen, and Ping Luo.
\newblock Manganinja: Line art colorization with precise reference following.
\newblock In \emph{2025 IEEE/CVF Conference on Computer Vision and Pattern
  Recognition (CVPR)}, pages 5666--5677. IEEE, 2025.

\bibitem[Luo et~al.(2023)Luo, Dunlap, Park, Holynski, and Darrell]{23}
Grace Luo, Lisa Dunlap, Dong~Huk Park, Aleksander Holynski, and Trevor Darrell.
\newblock Diffusion hyperfeatures: Searching through time and space for
  semantic correspondence.
\newblock \emph{Advances in Neural Information Processing Systems},
  36:\penalty0 47500--47510, 2023.

\bibitem[Maejima et~al.(2019)Maejima, Kubo, Funatomi, Yotsukura, Nakamura, and
  Mukaigawa]{22}
Akinobu Maejima, Hiroyuki Kubo, Takuya Funatomi, Tatsuo Yotsukura, Satoshi
  Nakamura, and Yasuhiro Mukaigawa.
\newblock Graph matching based anime colorization with multiple references.
\newblock In \emph{ACM SIGGRAPH 2019 Posters}, pages 1--2, 2019.

\bibitem[Maejima et~al.(2024)Maejima, Shinagawa, Kubo, Funatomi, Yotsukura,
  Nakamura, and Mukaigawa]{14}
Akinobu Maejima, Seitaro Shinagawa, Hiroyuki Kubo, Takuya Funatomi, Tatsuo
  Yotsukura, Satoshi Nakamura, and Yasuhiro Mukaigawa.
\newblock Continual few-shot patch-based learning for anime-style colorization.
\newblock \emph{Computational Visual Media}, 10\penalty0 (4):\penalty0
  705--723, 2024.

\bibitem[Meng et~al.(2025)Meng, Ouyang, Wang, Wang, Wang, Cheng, Liu, Shen, and
  Qu]{13}
Yihao Meng, Hao Ouyang, Hanlin Wang, Qiuyu Wang, Wen Wang, Ka~Leong Cheng,
  Zhiheng Liu, Yujun Shen, and Huamin Qu.
\newblock Anidoc: Animation creation made easier.
\newblock In \emph{2025 IEEE/CVF Conference on Computer Vision and Pattern
  Recognition (CVPR)}, pages 18187--18197. IEEE, 2025.

\bibitem[Nagata and Kaneko(2025)]{2}
Kazuma Nagata and Naoshi Kaneko.
\newblock Dacon: Dino for anime paint bucket colorization with any number of
  reference images.
\newblock In \emph{2025 IEEE/CVF International Conference on Computer Vision
  (ICCV)}, pages 17899--17908. IEEE, 2025.

\bibitem[Oquab et~al.(2024)Oquab, Darcet, Moutakanni, Vo, Szafraniec, Khalidov,
  Fernandez, HAZIZA, Massa, El-Nouby, Assran, Ballas, Galuba, Howes, Huang, Li,
  Misra, Rabbat, Sharma, Synnaeve, Xu, Jegou, Mairal, Labatut, Joulin, and
  Bojanowski]{43}
Maxime Oquab, Timoth{\'e}e Darcet, Th{\'e}o Moutakanni, Huy~V. Vo, Marc
  Szafraniec, Vasil Khalidov, Pierre Fernandez, Daniel HAZIZA, Francisco Massa,
  Alaaeldin El-Nouby, Mido Assran, Nicolas Ballas, Wojciech Galuba, Russell
  Howes, Po-Yao Huang, Shang-Wen Li, Ishan Misra, Michael Rabbat, Vasu Sharma,
  Gabriel Synnaeve, Hu Xu, Herve Jegou, Julien Mairal, Patrick Labatut, Armand
  Joulin, and Piotr Bojanowski.
\newblock {DINO}v2: Learning robust visual features without supervision.
\newblock \emph{Transactions on Machine Learning Research}, 2024.
\newblock Featured Certification.

\bibitem[Ravi et~al.(2025)Ravi, Gabeur, Hu, Hu, Ryali, Ma, Khedr, R\"{a}dle,
  Rolland, Gustafson, Mintun, Pan, Alwala, Carion, Wu, Girshick, Dollar, and
  Feichtenhofer]{46}
Nikhila Ravi, Valentin Gabeur, Yuan-Ting Hu, Ronghang Hu, Chaitanya Ryali,
  Tengyu Ma, Haitham Khedr, Roman R\"{a}dle, Chloe Rolland, Laura Gustafson,
  Eric Mintun, Junting Pan, Kalyan~Vasudev Alwala, Nicolas Carion, Chao-Yuan
  Wu, Ross Girshick, Piotr Dollar, and Christoph Feichtenhofer.
\newblock {SAM} 2: Segment anything in images and videos.
\newblock In \emph{International Conference on Learning Representations}, pages
  28085--28128, 2025.

\bibitem[Rombach et~al.(2022)Rombach, Blattmann, Lorenz, Esser, and Ommer]{44}
Robin Rombach, Andreas Blattmann, Dominik Lorenz, Patrick Esser, and Bj\"orn
  Ommer.
\newblock High-resolution image synthesis with latent diffusion models.
\newblock In \emph{Proceedings of the IEEE/CVF Conference on Computer Vision
  and Pattern Recognition (CVPR)}, pages 10684--10695, 2022.

\bibitem[Sangkloy et~al.(2017)Sangkloy, Lu, Fang, Yu, and Hays]{33}
Patsorn Sangkloy, Jingwan Lu, Chen Fang, Fisher Yu, and James Hays.
\newblock Scribbler: Controlling deep image synthesis with sketch and color.
\newblock In \emph{2017 IEEE Conference on Computer Vision and Pattern
  Recognition (CVPR)}, pages 6836--6845. IEEE, 2017.

\bibitem[Sato et~al.(2014)Sato, Matsui, Yamasaki, and Aizawa]{20}
Kazuhiro Sato, Yusuke Matsui, Toshihiko Yamasaki, and Kiyoharu Aizawa.
\newblock Reference-based manga colorization by graph correspondence using
  quadratic programming.
\newblock In \emph{SIGGRAPH Asia 2014 Technical Briefs}, pages 1--4, 2014.

\bibitem[Shi et~al.(2016)Shi, Caballero, Husz{\'a}r, Totz, Aitken, Bishop,
  Rueckert, and Wang]{28}
Wenzhe Shi, Jose Caballero, Ferenc Husz{\'a}r, Johannes Totz, Andrew~P Aitken,
  Rob Bishop, Daniel Rueckert, and Zehan Wang.
\newblock Real-time single image and video super-resolution using an efficient
  sub-pixel convolutional neural network.
\newblock In \emph{Proceedings of the IEEE conference on computer vision and
  pattern recognition}, pages 1874--1883, 2016.

\bibitem[Sim{\'e}oni et~al.(2026)Sim{\'e}oni, Vo, Seitzer, Baldassarre, Oquab,
  Jose, Khalidov, Szafraniec, Yi, Ramamonjisoa, Massa, HAZIZA, Wehrstedt, Wang,
  Darcet, Moutakanni, Sentana, Roberts, Vedaldi, Tolan, Brandt, Couprie,
  Mairal, Jegou, Labatut, and Bojanowski]{45}
Oriane Sim{\'e}oni, Huy~V. Vo, Maximilian Seitzer, Federico Baldassarre, Maxime
  Oquab, Cijo Jose, Vasil Khalidov, Marc Szafraniec, Seung~Eun Yi, Michael
  Ramamonjisoa, Francisco Massa, Daniel HAZIZA, Luca Wehrstedt, Jianyuan Wang,
  Timoth{\'e}e Darcet, Th{\'e}o Moutakanni, Leonel Sentana, Claire Roberts,
  Andrea Vedaldi, Jamie Tolan, John Brandt, Camille Couprie, Julien Mairal,
  Herve Jegou, Patrick Labatut, and Piotr Bojanowski.
\newblock {DINO}v3.
\newblock \emph{Transactions on Machine Learning Research}, 2026.
\newblock Featured Certification.

\bibitem[Suri et~al.(2024)Suri, Walmer, Gupta, and Shrivastava]{7}
Saksham Suri, Matthew Walmer, Kamal Gupta, and Abhinav Shrivastava.
\newblock Lift: A surprisingly simple lightweight feature transform for dense
  vit descriptors.
\newblock In \emph{European Conference on Computer Vision}, pages 110--128.
  Springer, 2024.

\bibitem[Tang et~al.(2023)Tang, Jia, Wang, Phoo, and Hariharan]{24}
Luming Tang, Menglin Jia, Qianqian Wang, Cheng~Perng Phoo, and Bharath
  Hariharan.
\newblock Emergent correspondence from image diffusion.
\newblock \emph{Advances in neural information processing systems},
  36:\penalty0 1363--1389, 2023.

\bibitem[Tang et~al.(2025)Tang, Guo, Liu, Wang, Hua, Zhong, Xiao, Huang, Song,
  Liang, et~al.]{12}
Yunlong Tang, Junjia Guo, Pinxin Liu, Zhiyuan Wang, Hang Hua, Jia-Xing Zhong,
  Yunzhong Xiao, Chao Huang, Luchuan Song, Susan Liang, et~al.
\newblock Generative ai for cel-animation: A survey.
\newblock In \emph{2025 IEEE/CVF International Conference on Computer Vision
  Workshops (ICCVW)}, pages 3837--3850. IEEE, 2025.

\bibitem[Tschannen et~al.(2025)Tschannen, Gritsenko, Wang, Naeem,
  Alabdulmohsin, Parthasarathy, Evans, Beyer, Xia, Mustafa, Hénaff, Harmsen,
  Steiner, and Zhai]{47}
Michael Tschannen, Alexey Gritsenko, Xiao Wang, Muhammad~Ferjad Naeem, Ibrahim
  Alabdulmohsin, Nikhil Parthasarathy, Talfan Evans, Lucas Beyer, Ye Xia, Basil
  Mustafa, Olivier Hénaff, Jeremiah Harmsen, Andreas Steiner, and Xiaohua
  Zhai.
\newblock {SigLIP} 2: Multilingual vision-language encoders with improved
  semantic understanding, localization, and dense features, 2025.

\bibitem[Xing et~al.(2024)Xing, Liu, Xia, Zhang, Wang, Shan, and Wong]{17}
Jinbo Xing, Hanyuan Liu, Menghan Xia, Yong Zhang, Xintao Wang, Ying Shan, and
  Tien-Tsin Wong.
\newblock Tooncrafter: Generative cartoon interpolation.
\newblock \emph{ACM Transactions on Graphics (TOG)}, 43\penalty0 (6):\penalty0
  1--11, 2024.

\bibitem[Xue et~al.(2025)Xue, Elflein, Leal-Taix{\'e}, and Zhou]{10}
Fei Xue, Sven Elflein, Laura Leal-Taix{\'e}, and Qunjie Zhou.
\newblock Matcha: Towards matching anything.
\newblock In \emph{2025 IEEE/CVF Conference on Computer Vision and Pattern
  Recognition (CVPR)}, pages 27081--27091. IEEE, 2025.

\bibitem[Zhang et~al.(2023{\natexlab{a}})Zhang, Herrmann, Hur, Polania~Cabrera,
  Jampani, Sun, and Yang]{8}
Junyi Zhang, Charles Herrmann, Junhwa Hur, Luisa Polania~Cabrera, Varun
  Jampani, Deqing Sun, and Ming-Hsuan Yang.
\newblock A tale of two features: Stable diffusion complements dino for
  zero-shot semantic correspondence.
\newblock \emph{Advances in Neural Information Processing Systems},
  36:\penalty0 45533--45547, 2023{\natexlab{a}}.

\bibitem[Zhang et~al.(2024)Zhang, Herrmann, Hur, Chen, Jampani, Sun, and
  Yang]{9}
Junyi Zhang, Charles Herrmann, Junhwa Hur, Eric Chen, Varun Jampani, Deqing
  Sun, and Ming-Hsuan Yang.
\newblock Telling left from right: Identifying geometry-aware semantic
  correspondence.
\newblock In \emph{2024 IEEE/CVF Conference on Computer Vision and Pattern
  Recognition (CVPR)}, pages 3076--3085. IEEE, 2024.

\bibitem[Zhang et~al.(2018)Zhang, Li, Wong, Ji, and Liu]{35}
Lvmin Zhang, Chengze Li, Tien-Tsin Wong, Yi Ji, and Chunping Liu.
\newblock Two-stage sketch colorization.
\newblock \emph{ACM Transactions on Graphics (TOG)}, 37\penalty0 (6):\penalty0
  1--14, 2018.

\bibitem[Zhang et~al.(2021)Zhang, Li, Simo-Serra, Ji, Wong, and Liu]{34}
Lvmin Zhang, Chengze Li, Edgar Simo-Serra, Yi Ji, Tien-Tsin Wong, and Chunping
  Liu.
\newblock User-guided line art flat filling with split filling mechanism.
\newblock In \emph{2021 IEEE/CVF Conference on Computer Vision and Pattern
  Recognition (CVPR)}, pages 9884--9893. IEEE, 2021.

\bibitem[Zhang et~al.(2023{\natexlab{b}})Zhang, Rao, and Agrawala]{31}
Lvmin Zhang, Anyi Rao, and Maneesh Agrawala.
\newblock Adding conditional control to text-to-image diffusion models.
\newblock In \emph{2023 IEEE/CVF International Conference on Computer Vision
  (ICCV)}, pages 3813--3824. IEEE, 2023{\natexlab{b}}.

\bibitem[Zhang et~al.(2026)Zhang, Du, Wei, and Li]{18}
Xulu Zhang, Haoqian Du, Xiao-Yong Wei, and Qing Li.
\newblock Omnicolor: A unified framework for multi-modal lineart colorization.
\newblock In \emph{European Conference on Computer Vision}, pages 381--399.
  Springer, 2026.

\bibitem[Zhu et~al.(2016)Zhu, Liu, Wong, and Heng]{21}
Haichao Zhu, Xueting Liu, Tien-Tsin Wong, and Pheng-Ann Heng.
\newblock Globally optimal toon tracking.
\newblock \emph{ACM Transactions on Graphics (TOG)}, 35\penalty0 (4):\penalty0
  1--10, 2016.

\bibitem[Zou et~al.(2019)Zou, Mo, Gao, Du, and Fu]{32}
Changqing Zou, Haoran Mo, Chengying Gao, Ruofei Du, and Hongbo Fu.
\newblock Language-based colorization of scene sketches.
\newblock \emph{ACM Transactions on Graphics (TOG)}, 38\penalty0 (6):\penalty0
  1--16, 2019.

\end{thebibliography}
}
\end{document}